%% file: v9.2.2.tex
\documentclass[journal]{IEEEtran}
\usepackage[T1]{fontenc}
\usepackage{cite}
\usepackage{graphicx}
\usepackage{amsmath,amssymb,bm}
\usepackage{array,booktabs}
\usepackage{rotating}
\usepackage{wasysym}
\usepackage{tikz}
\usepackage{microtype}
\usepackage{flushend}
\usepackage[hidelinks]{hyperref}
\hypersetup{pdftitle={Motion Retargeting for Physical AI: The Data Translation Layer from Biological Motion to Robot Skill},pdfauthor={Chengxu Zhou, Lingfan Bao, Tianhu Peng, Yiyang Jia}}
\newcolumntype{P}[1]{>{\raggedright\arraybackslash}p{#1}}
\newlength{\tablecontentwidth}
\newcolumntype{C}[1]{>{\centering\arraybackslash}p{#1}}
\newcolumntype{M}[1]{>{\raggedright\arraybackslash}m{#1}}
\newcolumntype{Z}[1]{>{\centering\arraybackslash}m{#1}}
\newcommand{\tablebodyfont}{\footnotesize}
\newcommand{\says}[1]{\text{\footnotesize #1}} 
\newcommand{\tablelayout}{\tablebodyfont\setlength{\tabcolsep}{4pt}%
  \setlength{\lineskiplimit}{-1pt}\renewcommand{\arraystretch}{1.2}}
\newcommand{\figurestyle}{\fontfamily{qhv}\selectfont
  \definecolor{grnd}{HTML}{009E73}\definecolor{ink}{HTML}{3B4A5A}\definecolor{fid}{HTML}{6A51A3}%
  \colorlet{bgrobot}{grnd!50!gray!8}\colorlet{bgforce}{fid!16}%
  \def\fhead{\fontsize{7.5}{9}\selectfont\bfseries}\def\fbody{\fontsize{7}{8.2}\selectfont}\def\fnote{\fontsize{6}{7}\selectfont}}
\newcounter{tablepart}

\begin{document}
\title{\bf Motion Retargeting for Physical AI:\\ The Data Translation Layer\\ from Biological Motion to Robot Skill}
\author{Chengxu Zhou, Lingfan Bao, Tianhu Peng and Yiyang Jia
\thanks{The authors are with the Humanoid Robotics Lab, Department of Computer Science, University College London, UK. \tt\small chengxu.zhou@ucl.ac.uk}}
\markboth{}{}
\maketitle

\bstctlcite{IEEEtranctl}

\begin{abstract}
Robots increasingly acquire skills from recordings of people and animals, but their own bodies differ, and each movement must be translated into one they can execute. This step, \emph{motion retargeting}, forms the data translation layer of physical AI, yet is widely expected to become unnecessary as data accumulate, learning improves and robots grow more human-like. Drawing on 152 systems and 199 comparative studies, we argue that it will remain, because none of these developments reliably recovers what a skill loses in translation. To make this loss explicit, we formulate retargeting as one optimisation problem whose parts define five \emph{Retargeting Readiness Levels}, from resemblance through joint limits, contacts and dynamics to the person's force. No system reaches the last level, and success rates can hide the missing force, as when a robot hand held a cup in every trial while squeezing twice as hard as necessary. One movement permits many forces, so recording more movement cannot reveal the one applied. Nor does stronger learning compensate for a faulty translation, whose errors cost strong and weak learners about equally. A human-like body eases the transfer of posture, yet even for a simulated humanoid the translation decided whether a dance could be learned. Without new training, skills expressed as posture have not passed between bodies or hands of different kinds, whereas those expressed as the person's effect on the world have. We therefore propose recording this effect in full, including the purpose and force of every contact, and leaving posture to each robot.
\end{abstract}


\section{Introduction}\label{sec:intro}

Carrying a heavy box up a flight of stairs is more demanding than it looks. The box hides the steps, so the feet have to feel for them before taking the weight, while the trunk leans against the load and the hands press just hard enough that the box neither slips nor is crushed. People do all of this without conscious effort, and robots have begun to learn such skills from them, as was proposed for humanoids a quarter of a century ago~\cite{schaal-route}. Thousands of hours of everyday activity have been recorded~\cite{ego4d}, and humanoids trained on human motion already dance, climb and carry boxes~\cite{sonic,meshmimic,omniretarget}, while four-legged robots have learned to trot and to spin from dogs~\cite{peng-animal-imitation}. No robot, however, can simply reproduce what another body has done. The proportions of a robot differ from ours, its joints and fingers are fewer, its motors have limits, and a posture that keeps a person upright may tip it over. The recorded movement must therefore be translated into one that the robot's own body can execute, a step known as \emph{motion retargeting}. The operator of a distant robot depends on it as well~\cite{tablis,nimbro-avatar}, and so does anyone who wants to give a prosthetic hand the grasp of a healthy one~\cite{contact-transfer}. What matters in each case is how much of the person's skill survives, which is the question of this Review.

\begin{figure*}
\centering
\includegraphics[width=\textwidth]{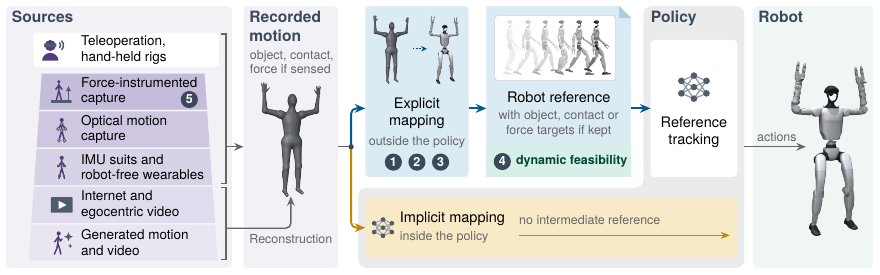}
\caption{The translation layer. Sources are stacked by how much each recording holds. Teleoperation and hand-held rigs stand apart because they translate while they record. Explicit methods hand a reference to the policy, while implicit ones keep the mapping inside it. Each number marks the step that settles a level. The fifth is settled at the source, since a force that was not recorded cannot be translated.}
\label{fig:pipeline}
\end{figure*}

Papers often give the step no more than a sentence, yet it sets a limit on everything that follows. What the translation keeps, the robot can practise from the outset, whereas what it loses has to be found again by trial and error or is never learned at all. The size of this effect became clear when a single two-minute dance was translated by several methods and each version was given to the same widely used learner~\cite{gmr,beyondmimic}. In one version the feet sank into the floor, a purely geometric fault, and the simulated humanoid could not learn the dance at all. With another it completed the dance in almost every trial. The dancer, the robot and the algorithm were the same, and only the translation had changed. Between the data and the learner there is thus a layer that decides what the learner is given (Fig.~\ref{fig:pipeline}), and this is why we call retargeting the \emph{data translation layer} of physical AI.

If so much depends on this layer, why is it so rarely discussed? Many expect it to become unnecessary, and three developments seem to support this. The first is the growth of data. A model that has been trained on data from enough different robots begins to learn from human video without being told how the two bodies correspond~\cite{pi-human-to-robot}. The second is the human-like body, which, it has been argued, lets a robot learn directly from human data~\cite{humanplus}. The third is learning itself. Policies, the trained controllers that turn what a robot senses into commands, have become so good at following a recorded motion~\cite{deepmimic,sonic} that they might be expected to compensate for the errors of a poor translation as well. Each of these expectations is reasonable, yet the evidence points the other way in all three cases. Whether anything can replace the translation depends on what a translation has to preserve, and this is the question to ask first.

What a translation has to preserve has grown with the tasks assigned to robots. In early machines that copied people, the copy matched the original and nothing had to be translated. In 1949 a pair of tongs, made to be worked from behind a window of lead glass, followed every movement of the operator's hand through linkages, and a cable closed them when the fingers squeezed~\cite{goertz-1949}. The question of what to preserve arose when the copy no longer matched the original. The robot hands of the 1980s had joints unlike ours and only three or four fingers, so that a recording from a glove had to be converted, joint by joint~\cite{hong-tan-1989} or into a pose that served the same purpose~\cite{pao-speeter-1989}. By 1993 what had to be preserved was the position of the fingertips, and an optimisation found at every instant the pose of the robot hand that came closest to it~\cite{rohling-1993}. Computer animation, which carries motions from one character to another, then gave the problem the name \emph{motion retargeting} and solved it for a whole movement at once, so that a figure of other proportions kept its feet on the floor and its hands on the box~\cite{gleicher-retargeting}. An animated character cannot fall, however, and its motion only had to look plausible. A humanoid can, and when humanoids were taught to gesture and to dance, the translation also had to respect the range of their joints~\cite{pollard-2002} and keep them from toppling over~\cite{nakaoka-dances}. Today's robots are meant to climb stairs, push carts and hand over cups, and in such work resemblance and balance are not enough. The robot also has to touch the right thing at the right moment and with the right force.

These demands form a ladder of five levels, each building on the one before, which we call the \emph{Retargeting Readiness Levels} (RRL). At the first level the translated motion resembles the original in its posture and rhythm or, where an object is moved, in the path of the object, but nothing ensures that a robot could perform it. At the second level the robot's joints can follow it, and at the third the robot touches what the person touched, at the same moment and for the same purpose. At the fourth it can carry the motion out without falling and without asking more of its motors than they can give. Only at the fifth does it also press as the person pressed, at every contact, from the soles on the steps to the palms on the box.

It is at this fifth level that the first of the three expectations, that of more data, fails. Below it, enough data may teach a model how two bodies correspond, and wherever the scene is known, better algorithms can reach the first four levels from the recorded motion, the scene and a model of the robot. None of these inputs, however, says how hard the person pressed. Although a body moves only by pressing against the world, its movement shows no more than the combined effect of the forces at work. While both feet are on the stairs, either leg may carry the greater part of the weight, and the hands may squeeze the box lightly or firmly. The movement is the same in every case, and neither a camera nor a motion capture suit would show a difference. The tongs of 1949, by contrast, had passed the force on, through the cable that carried the squeeze of the operator's fingers. When a recording took the place of the cable, the force was lost, and how firmly a person pressed is now known only if a sensor measured it at the time. A robot may therefore learn from a million hours of people at work that contain no record of how firmly they stood, pushed or held on. Nor is the loss easily noticed. Robots are judged by how often they succeed, and a step that lands too hard or a grip twice as firm as necessary can succeed just as often, as long as nothing breaks.

The second expectation, that a human-like body can do without a translation, does not hold even for humanoids, as the two-minute dance has shown. Nor is likeness, on which the expectation rests, what carries a skill from one body to another. If it were, a skill could not pass to a robot of another kind, yet in 14 systems it has done so without new training (Section~\ref{sec:travel}). In one of them even a flying robot put a peg into a hole, guided by a policy that had learned from people with a gripper in their hands~\cite{rid3732}. Most of them, 11 of the 14, transferred what the person did to the world, and in none did a robot take over the posture of a body or a hand of another kind.

The third expectation, that learning will compensate for the errors of the translation, has done the most to shape the field. Because policies seemed to tolerate almost any translation, most methods stayed on the lower levels, and only in the last year have those that preserve contact and balance become common. The tolerance was smaller than it appeared, however, for many of the motions that a robot could not follow had simply been left out of its training. Where an error in the translation was corrected, moreover, robots have almost always learned better from the corrected version, whether their learning method was weak or strong. Learning is thus no substitute for a good translation.

Earlier reviews have covered retargeting only in part (Table~\ref{tab:surveys}). Surveys of teleoperation, humanoid control and learning from video treat it as one block in a longer pipeline, and the few that make it their subject are confined to the mapping of the hand~\cite{rid2561,rid2846}, to walking~\cite{rid2341} or to the faces of animated characters~\cite{facial-retarget-review}. None follows a skill all the way from the person to the robot and asks what survives, as this Review does. It covers the methods that turn recorded motion, mostly of people and sometimes of animals, into robot motion, the data they draw on and the policies they feed, from the teleoperated hands of the 1980s to the end of 2026. The argument rests on 152 systems graded on the five levels, on 199 studies that changed the translation or the use of force and compared the results, and on 63 systems, the 14 above among them, that were tried on a robot of another kind.

\begin{table}
\tablelayout
\setlength{\tablecontentwidth}{\dimexpr\columnwidth-2\tabcolsep\relax}
\caption{Reviews that touch on motion retargeting. Most treat it as one step of a larger subject.}
\label{tab:surveys}
\centering
\begin{tabular}{@{}P{0.55\tablecontentwidth}P{0.45\tablecontentwidth}@{}}
\toprule
Subject of the review & Treatment of retargeting \\
\midrule
Mapping of hand motion~\cite{rid2561,rid2846} & main subject, kinematics of the hand \\
Imitation for walking~\cite{rid2341} & taxonomy of motion transfer for bipeds \\
Character and facial animation~\cite{mourot-cgf,facial-retarget-review} & between characters, no robots \\
Humanoid teleoperation~\cite{teleop-humanoid-survey,rid2850} & one block of the pipeline \\
Humanoid and legged control~\cite{wbc-survey-ssrn,rid27,gu-locomotion-review,legged-next-decade,tmech-loco-manip,il-legged-survey,bfm-survey} & a sentence to a subsection \\
Dexterous and contact-rich manipulation~\cite{dex-hands-survey,rid319,rid1322,tf-art} & part of the data, loss of force noted \\
Learning from human video~\cite{il-video-survey,rid961,rid464,rid2078} & paper by paper, not classified \\
Transfer between robots~\cite{embodiment-gap-survey,rid2440} & implicit methods, or a few sentences \\
\midrule
\textbf{This Review} & \textbf{the whole layer, from motion to force} \\
\bottomrule
\end{tabular}
\end{table}

We begin by formulating retargeting as a single optimisation problem, which yields the five levels and shows why force requires separate treatment (Section~\ref{sec:problem}). Section~\ref{sec:sources} then takes up the first expectation and examines what the available data can supply. The other two depend on what the methods achieve, and so Sections~\ref{sec:explicit} and~\ref{sec:implicit} first describe the explicit methods, which write the translation down, and the implicit ones, which seem to do without it. Section~\ref{sec:map} then places the explicit methods on the ladder and asks what a human-like body contributes, and Section~\ref{sec:consumers} asks what learning can repair and when the person's force is needed. The Review ends with recommendations (Section~\ref{sec:road}), of which the most urgent is to record force with the motion.

\section{One Problem, Five Levels}\label{sec:problem}

\begin{figure*}
\centering
\includegraphics[width=\textwidth]{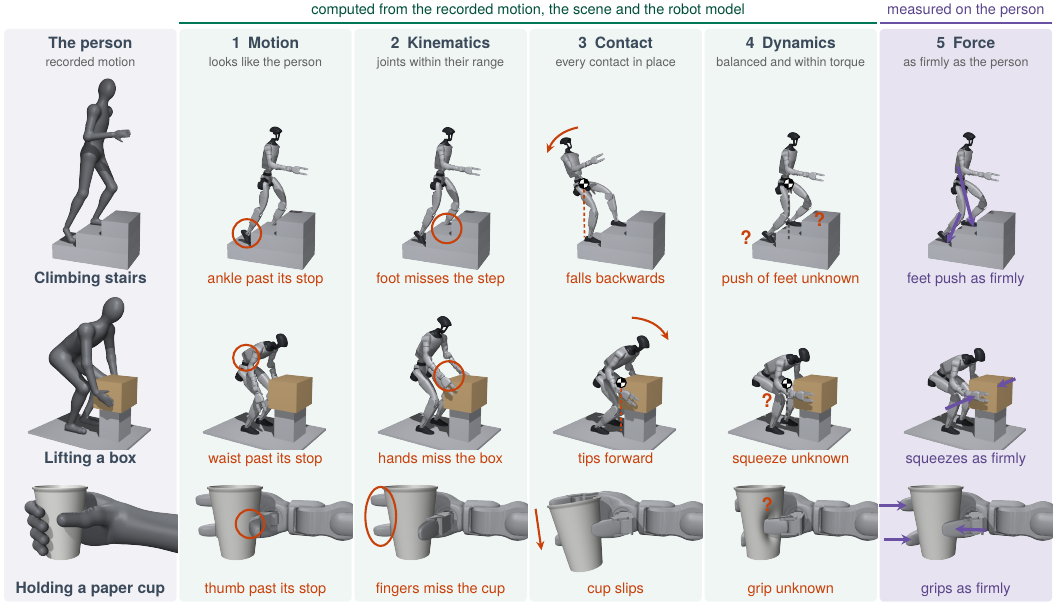}
\caption{Each level removes the fault (red) that the level below leaves in place. The chequered disc marks the centre of mass, and purple arrows show forces.}
\label{fig:levels}
\end{figure*}

When a movement passes from one body to another, not all of its properties can be preserved, and every retargeting method makes its own choice of what to keep. This section formulates that choice as a single optimisation problem, in which very different methods can be compared line by line, and derives five levels from it (Fig.~\ref{fig:levels} and Table~\ref{tab:rrl}).

Fig.~\ref{fig:pipeline} shows where the choice is made. The path begins with a recording of a person or an animal, the \emph{source}. An \emph{explicit} method turns the source into a motion of the robot, the \emph{reference}, which can be looked at, repaired and replayed before a policy or a controller follows it. An \emph{implicit} method leaves the choice to the training of a policy and yields actions instead of a reference. Both have to make this choice, but only the explicit method shows the result before the robot moves, and so we state the problem for the reference.

\begin{table*}
\tablelayout
\setlength{\tablecontentwidth}{\dimexpr\textwidth-10\tabcolsep\relax}
\caption{The Retargeting Readiness Levels (RRL). Each level requires all lower ones, and a method stands on the highest level that its paper shows for the motion it hands on.}
\label{tab:rrl}
\centering
\begin{tabular}{@{}P{0.09\tablecontentwidth}P{0.062\tablecontentwidth}P{0.195\tablecontentwidth}P{0.236\tablecontentwidth}P{0.155\tablecontentwidth}P{0.262\tablecontentwidth}@{}}
\toprule
Level & Equation & What the level guarantees & A box carried up the stairs & What must be known & What a paper has to show \\
\midrule
1 Motion & \eqref{eq:like-motion} & the movement looks like the person's, or a tool or an object follows the same path & the legs step and the arms reach as the person's did, even if an ankle would have to bend further than it can & the recorded motion and the proportions of the robot & the posture, or the path of the tool or the object, is mapped onto the robot \\ \addlinespace[2pt]
2 Kinematics & \eqref{eq:kin} & every joint can follow the movement & the ankle stays within its range, but the shorter leg misses the step & + range and speed of the joints & the method keeps to the joint limits or discards what exceeds them \\ \addlinespace[2pt]
3 Contact & \eqref{eq:contact} & the robot touches what the person touched, at the same moment and for the same purpose & the foot is on the step and the palms are on the box, while the body may be falling backwards & + the scene and its objects & the contacts are taken from the recording and enforced, or measured in the result; contacts that a policy finds for itself do not count \\ \addlinespace[2pt]
4 Dynamics & \eqref{eq:dyn}, \eqref{eq:cone} & the movement can be carried out without falling, slipping or overloading a motor & the robot climbs and the box stays in its hands & + masses, motors and friction & the motion obeys torque limits, friction and balance, or a model of the robot has carried it out in simulation \\ \addlinespace[2pt]
5 Force & \eqref{eq:like-force} & the robot presses as firmly as the person did, by share of the weight, margin of the grip or newtons & the legs share the load and the palms hold the box as the person's did & + forces measured on the person, limits of the grip & the complete force of the person, at every contact where the person pressed, is part of what the robot has to reproduce \\
\bottomrule
\end{tabular}
\end{table*}

\subsection{One Optimisation Problem}\label{sec:formulation}

Consider again the person who carries a box up the stairs. The recording $\bm{x}_s$ holds the path of the body and the path of the box, and $\bm{f}_s$ stands for the forces with which the person pressed, as far as sensors measured them. The translation has to find four things together, the motion $\bm{q}$ of the robot's trunk and joints, the motion $\bm{o}$ of the object, here the box, the torques $\bm{\tau}$ of the motors, and the force $\bm{\lambda}_i$ at every contact $i$ between the robot and the world. Such a contact may be a sole, a palm, a fingertip, a forearm or a shoulder. A contact can push and can also resist twisting and tilting, so $\bm{\lambda}_i$ has six components, three of force and three of moment, and we say force for short. A complete translation solves
\begin{subequations}\label{eq:problem}
\renewcommand{\minalignsep}{6pt}
\begin{align}
\min_{\bm{q},\,\bm{o},\,\bm{\tau},\,\bm{\lambda}}\ \ & \ell_{\mathrm{m}}(\bm{q},\bm{o};\bm{x}_s) && \says{move like the person}\label{eq:like-motion}\\[-2pt]
& {}+\ell_{\mathrm{f}}(\bm{\lambda};\bm{f}_s) && \says{press like the person}\label{eq:like-force}\\
\text{s.t.}\ \ & \bm{q}\in\mathcal{Q},\ \ \dot{\bm{q}}\in\mathcal{V} && \says{joint limits}\label{eq:kin}\\
& \phi_i(\bm{q},\bm{o})=0,\ \ i\in\mathcal{C}_s(t) && \says{same contacts}\label{eq:contact}\\
& \bm{M}\ddot{\bm{q}}+\bm{h}=\bm{S}^{\top}\bm{\tau}+\bm{J}^{\top}\bm{\lambda} && \says{Newton's law}\label{eq:dyn}\\
& \bm{\tau}\in\mathcal{U},\ \ \bm{\lambda}_i\in\mathcal{K}_i. && \says{motors and friction}\label{eq:cone}
\end{align}
\end{subequations}
The objective asks for similarity to the person, first in movement~\eqref{eq:like-motion} and then in force~\eqref{eq:like-force}, while the constraints~\eqref{eq:kin} to~\eqref{eq:cone} say what the motion has to respect, namely the body of the robot, the contacts of the person and the laws of mechanics.

The motion term $\ell_{\mathrm{m}}$ measures how far the robot deviates from the recording. In its most common form it compares a few points of the two bodies, such as the head, the knees and the palms, together with the path of the object,
\begin{equation}\label{eq:motion}
\begin{aligned}
\ell_{\mathrm{m}}(\bm{q},\bm{o};\bm{x}_s)=\sum_t\Big(&\sum_k w_k\,\big\|\bm{p}_k(\bm{q}_t)-\hat{\bm{p}}_{k,t}\big\|^2\\[-4pt]
&{}+w_o\,\big\|\bm{o}_t-\hat{\bm{o}}_t\big\|^2\Big).
\end{aligned}
\end{equation}
Here $\bm{p}_k(\bm{q}_t)$ is the position of point $k$ on the robot at time $t$. The two targets marked with a hat come from the recording $\bm{x}_s$, where $\hat{\bm{p}}_{k,t}$ is the position of the same point on the person, after the two bodies have been matched and rescaled~\cite{correspondence-problem}, and $\hat{\bm{o}}_t$ is the recorded pose of the object. The weights $w_k$ and $w_o$ set the priorities. A method for dancing puts all the weight on the body, whereas a method for assembly may put it on the object.

The motion term asks neither whether the robot can carry the motion out nor whether it touches what the person touched, and the constraints add both. Constraint~\eqref{eq:kin} keeps every joint within its range $\mathcal{Q}$ and speed $\mathcal{V}$. Constraint~\eqref{eq:contact} ties the body to the world. For every contact $i$ in the set $\mathcal{C}_s(t)$ that the person made at time $t$, it closes the gap $\phi_i$ between the surface and the part of the robot that takes over this contact. Constraint~\eqref{eq:dyn} is Newton's law for the robot. The inertia $\bm{M}\ddot{\bm{q}}$ and the forces $\bm{h}$ due to gravity and velocity are balanced by the motor torques, which the matrix $\bm{S}$ assigns to the joints, and by the contact forces, stacked in $\bm{\lambda}$, which the Jacobian $\bm{J}$ carries to the trunk and the joints. The object, whose motion is $\bm{o}$, obeys an equation of the same form, with the contact forces reversed. Constraint~\eqref{eq:cone} keeps the torques within the strength $\mathcal{U}$ of the motors and the force at each contact within the set $\mathcal{K}_i$ that friction and contact size allow, so that no contact slips or tilts.

A motion that satisfies all of this can be carried out, yet one thing is still undecided, as the box shows. The palms can press just hard enough that it does not slip, or almost hard enough to crush it, and in either case every constraint is met and the box travels along the same path. The person chose one of these forces to suit the box, and this choice is handed on by the force term
\begin{equation}\label{eq:force}
\ell_{\mathrm{f}}(\bm{\lambda};\bm{f}_s)=\sum_t\sum_{i\in\mathcal{C}_s(t)}\big\|\bm{\lambda}_{i,t}-\hat{\bm{\lambda}}_{i,t}\big\|_{\bm{W}}^2 .
\end{equation}
Just as $\hat{\bm{p}}_{k,t}$ in~\eqref{eq:motion} is where a point of the person was, converted to the size of the robot, $\hat{\bm{\lambda}}_{i,t}$ is how the person pressed at contact $i$, converted to what the robot has to do there. The term thus asks the robot to press where and when the person pressed and, by the measure of its own body, as firmly, while the matrix $\bm{W}$ weighs forces against moments. Where the robot has fewer contacts than the person, or more, the forces that serve the same purpose are first added up and then shared out again. The conversion, which Section~\ref{sec:force-recorded} explains, starts from the measured forces $\bm{f}_s$, so the recording has to contain them.

No method yet solves the whole problem. Each solves some of its lines and leaves the rest to the policy that follows the reference. Comparing a method with~\eqref{eq:like-motion} to~\eqref{eq:cone} therefore shows at once what it settles and what it leaves open.

\subsection{Five Levels}\label{sec:rrl}

The parts of the problem give the five Retargeting Readiness Levels (Table~\ref{tab:rrl}). The motion term~\eqref{eq:like-motion} gives the first, the joint limits~\eqref{eq:kin} the second, the contacts~\eqref{eq:contact} the third, the laws of mechanics with the limits of motors and friction, \eqref{eq:dyn} and~\eqref{eq:cone}, the fourth, and the force term~\eqref{eq:like-force} the fifth. The levels are cumulative, so that level~3 includes levels~1 and~2, and they say how ready a translated motion is for the robot. They are designed for explicit retargeting and grade the translated motion itself, not the robot that follows it, because the robot's success also depends on the policy and would hide the faults of the translation. Implicit methods, which leave the translation to the training of a policy, produce no such motion and therefore receive no level.

At level~1 a video of the translated motion already looks convincing and is easily mistaken for success. The stairs show how much is still missing (Fig.~\ref{fig:levels}). The robot's legs step as the person's did, although an ankle may have to bend further than it can for the foot to reach the step. Level~2 brings the ankle back into its range, but on a leg shorter than the person's the foot then falls short. Level~3 places the foot on the step, and every contact of the person then has a counterpart that touches the same thing at the same moment and serves the same purpose, even if its exact place has shifted with the size of the body. The body above the foot may still be falling backwards, however, and only at level~4 is it balanced and strong enough to climb. What remains open is how hard the robot should press, and only level~5 takes this from the person.

The order of the levels is also the order in which knowledge has to be added, and not all of it can be added after the recording. The joint limits for level~2 and the masses and motors for level~4 belong to the robot and can be looked up years later, and the objects can still be weighed. The scene for level~3 can be rebuilt as long as the recording shows where its objects were. The force for level~5 is the one thing that cannot be supplied afterwards, for a reason that lies in mechanics.

\subsection{Why Force Has to Be Measured}\label{sec:force-recorded}

Whatever a person does, some part of the body presses against something, the soles against the floor or a step, the thighs against a chair, the hands against a rail, a box or a cup. A force acts at each of these contacts. As such forces set bodies in motion, it is tempting to calculate them from the movement, but the movement reveals only what they add up to~\cite{orin-centroidal}. This is as true of the person's own body, on which the floor, the chair and the box all press, as it is of an object in the hands, and in both cases the relation takes one line,
\begin{equation}\label{eq:balance}
\sum_i \bm{G}_i\,\bm{\lambda}_i=\bm{\lambda}_{\mathrm{sum}} .
\end{equation}
On the right stands what the movement demands, the force and the moment that carry the weight and accelerate the mass along its path. With the masses known, both follow from the recording. On the left are the forces at all contacts, each referred by a matrix $\bm{G}_i$ to the centre of mass. The line stands for six equations, and each contact brings six unknowns. While a person stands on one foot and touches nothing else, the two numbers match. The whole sum passes through that foot, and a translation that obeys the dynamics has the right force without measuring any. A second contact doubles the unknowns without adding an equation, and from then on the movement no longer determines how the contacts share the sum. Whatever can change in this way while the movement stays the same is called \emph{internal force}~\cite{bicchi-kumar}, which a camera can see only if something deforms.

The legs show this whenever both feet are on the ground, as they are for a moment at every step of a walk. A person who pauses on the stairs, with one foot on each of two steps, can rest more of the weight on the front leg or on the back leg without changing posture. Only the pressure under the soles tells the difference, and no camera sees it.

In the hands, too, a part of the force can stay hidden. When two palms hold a box still, the forces with which they lift it must add up to its weight, but the forces with which they squeeze it cancel out and leave no trace in the movement. Here the hidden part can at least be bounded, and in the simplest grip it is a single number. Let the palms press on opposite sides with a force $f$ at right angles to the surface, and let each of them carry half of the box by friction. Friction can carry at most $\mu f$, where $\mu$ is its coefficient. To hold a mass $m$ against gravity $g$ while it accelerates upwards at $a$, each palm must therefore press with at least
\begin{equation}\label{eq:pinch}
f_{\min}=\frac{m(g+a)}{2\mu} .
\end{equation}
A box of 3\,kg weighs about 30\,N, and each palm has to carry 15\,N of this as long as the box is not accelerated. With a friction coefficient of 0.5 it has to press with twice the force that it carries, which makes 30\,N for the box and, by the same reckoning, about 3\,N for a paper cup of 0.3\,kg. Any firmer squeeze, up to the force $f_{\max}$ that breaks the object, holds it just as well. For a sturdy box this range is wide, and the palms may press with 30\,N or with 90\,N, whereas for the cup it is narrow.

Within this range people do not choose at random. They press harder when a surface is slippery, keep a small reserve above the force at which the object would slip~\cite{westling-johansson-1984,johansson-flanagan-2009}, and hold fragile things more gently~\cite{gorniak-fragile-2010}. The choice of force is itself part of the skill.

A robot cannot simply repeat the same squeeze with hands that differ from ours. As long as it moves the same object along the same path, the sum in~\eqref{eq:balance} is the same as for the person, and so, in this grip, is the weight that each palm has to lift. The squeeze has to change, however, because both of its limits depend on the hand. A robot whose palms are more slippery than skin has to press harder than the person to hold the same box as safely, while wider fingertips may let it press harder before the box gives way. What can pass from one hand to another is the position of the squeeze between these limits, for it expresses how much reserve the person kept between dropping the box and crushing it. We call this position, which a study of human grip has used as well~\cite{gorniak-fragile-2010}, the \emph{grip margin}~$\rho$ and ask that it be the same for both,
\begin{equation}\label{eq:margin}
\rho=\underbrace{\frac{f-f_{\min}}{f_{\max}-f_{\min}}}_{\says{person}}=\underbrace{\frac{\hat f-f^{\,\mathrm{r}}_{\min}}{f^{\,\mathrm{r}}_{\max}-f^{\,\mathrm{r}}_{\min}}}_{\says{robot}} .
\end{equation}
The object slips when $\rho<0$, is held when $0\le\rho<1$ and breaks when $\rho\ge 1$. The left side is measured on the person, the limits on the right belong to the hand of the robot, and together they give the squeeze $\hat f$ that the robot needs. Combined with the weight that the palm has to lift, this squeeze forms the force $\hat{\bm{\lambda}}_{i,t}$ that was left open in~\eqref{eq:force}. The ratio serves other grips as well. With more fingers it is formed at each of them, with $f_{\min}$ as the load that the finger carries along the surface divided by $\mu$, and for an object that cannot be broken the strength of the hand takes the place of $f_{\max}$.

A grip also has to be adjusted while it lasts, and for this a margin serves better than a recorded curve of force. When an object begins to slide, the squeeze has fallen below the lower limit, and human fingers tighten in less than a tenth of a second~\cite{johansson-westling-1984}. A robot that knows which margin to keep can do the same with a sense of touch of its own, and may keep a little more in reserve if it reacts more slowly. One that replays a recorded force would press on unchanged while the object slid out of its hand.

Contacts that do not hold an object have measures of their own. A contact that supports the body, such as a sole on the floor or a hand on a rail, carries a share of the weight. This share means the same for a heavy body and a light one and can therefore pass over unchanged wherever the robot's body allows it. Multiplied by the weight of the robot and of whatever it carries, it gives the force in newtons. Where exerting a force is the task itself, as when a board is wiped or a cart is pushed, the force passes over unchanged in newtons. It has to be measured in full, because the board or the cart pushes back with a resistance that no camera sees, so that the movement does not show even the sum of the forces at the hands. The purpose of the contact therefore decides how a person's force is converted.

A force converted in this way can be put to use, because robots are able to press with a prescribed force. Robot arms have controlled force as well as position for more than forty years~\cite{raibert-hybrid-1981,hogan-impedance,khatib-operational}, and have learned both from demonstrations~\cite{kormushev-force-2011}. Today policies control force from the fingertips to the whole body. They press with the fingers as hard as in a demonstration given on the robot itself~\cite{rid1431}, change the stiffness of an arm as the task requires~\cite{acp} and let four-legged robots and whole humanoids push, pull a cart or yield to a touch~\cite{portela-force,falcon,compliance-aug,gentlehumanoid}. All of these controllers need a target for how firmly to press or how readily to yield.

A method that uses only the motion cannot supply this target and has to resort to a rule, which may ask for a small force that still holds~\cite{buss-gfo} or for one that keeps well clear of the limits of friction and of the motors~\cite{kerr-roth}. A rule can come close, as it does for the shift of the weight from foot to foot in ordinary walking~\cite{ren-gait-2008}, but it describes what people usually do and not what this person did. Nor does an estimate from video settle the matter. If it is made to fit the motion~\cite{ehsani-force}, every grip in the range fits equally well, and if it is made to resemble the forces in other recordings~\cite{pham-force-vision}, it returns once more what is usual. Neural networks do read the pressure of a hand on a flat surface~\cite{egopressure} from the colour of the skin and the shadow of the fingers~\cite{pressurevision}, but they have learned to do so from measured pressure and need to see the very place that a box or a cup hides. How firmly this person held this box, and how the two legs shared the load on the stairs, had to be measured at the time. Once the movement and the scene are recorded, the first four levels are a question of method, whereas the fifth is first of all a question of data.

\section{What Each Source Can Supply}\label{sec:sources}

\begin{figure}
\centering
\input{fig3}
\caption{What has been recorded on the largest scale is movement alone. Each row is one collection, named after itself or after the model that was trained on it, and the rows are sorted by what was recorded with the movement. An open dot marks touch that was recorded as a relative signal, which shows where and when something was touched but not how hard.}
\label{fig:sources}
\end{figure}
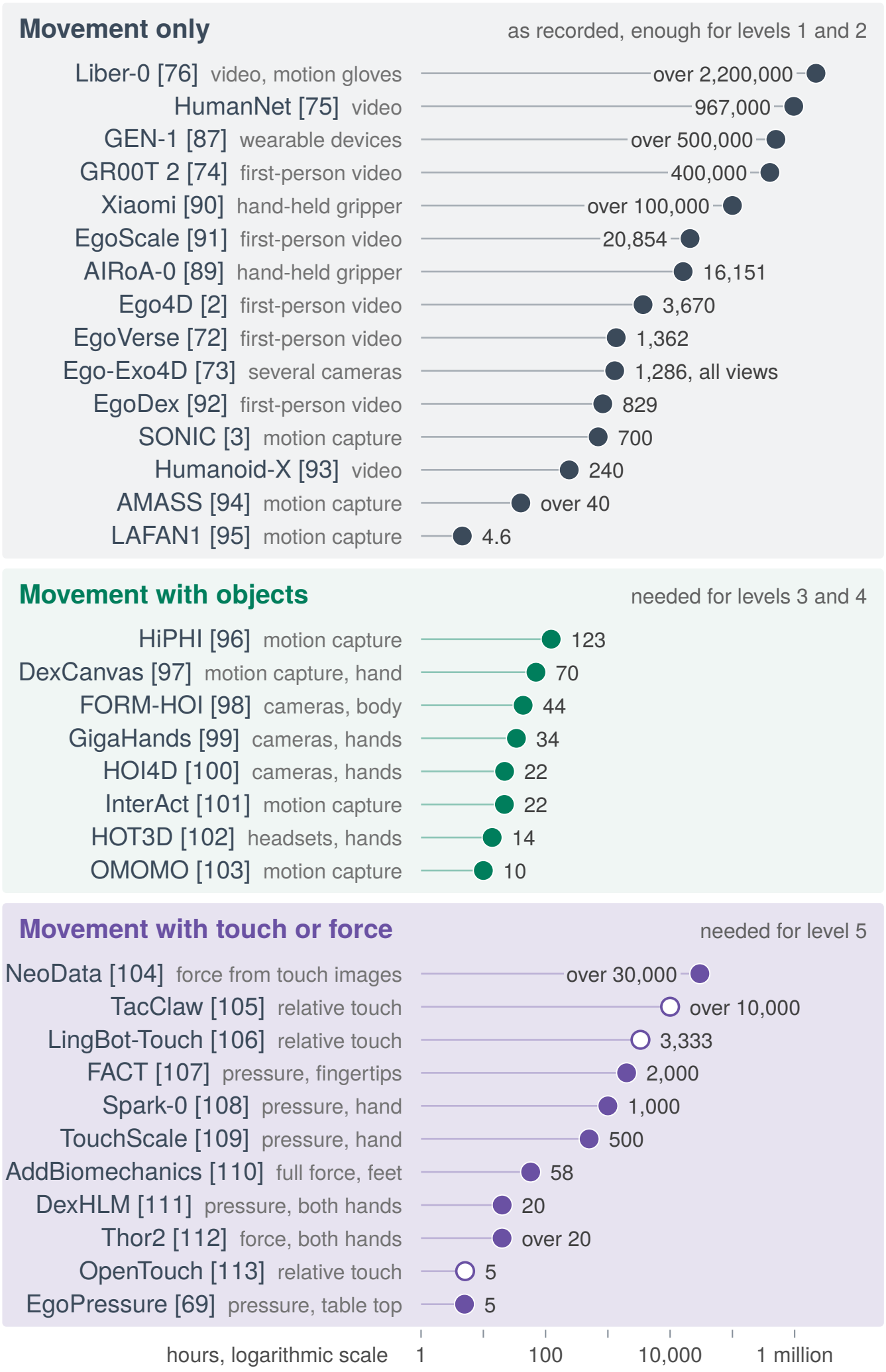

No translation can convey what was never recorded, so the level that a method can reach is partly decided before any method is chosen. Levels~1 and~2 need no more than the movement of the person. For levels~3 and~4 it must also be known what was touched and where it was, and level~5 needs the force. Sorted in this way, the collections behind robot learning show a pattern that the totals of hours conceal (Fig.~\ref{fig:sources}). Movement alone has been recorded for millions of hours, but as soon as the objects or the forces have to be recorded with it, the hours fall to some 30{,}000 at best, and often to tens or fewer.

The largest collections come from cameras, which people can wear while they cook, clean or repair. Such video has grown from 55 hours in the kitchens of 32 people~\cite{epic-kitchens} through thousands~\cite{ego4d,egoverse,ego-exo4d} to several hundred thousand~\cite{groot-2}. With third-person video added it comes to nearly a million~\cite{humannet}, and one company, which adds the movements of gloved hands, has more than two million of its own~\cite{liber-0}. A camera records only how a movement looks, however. The body that made it, the objects and the contacts all have to be reconstructed from the images, which neural networks do by fitting models of the human body and hand~\cite{smpl,smplx,mano} to every image~\cite{hamer,wham,gvhmr,tram}. These reconstructions have become good at posture but remain weak where contact is made. An image can show whether a hand is touching something~\cite{hands-100doh}, but hardly where, as the hand hides the object that it holds. At the feet, an error of a few centimetres in the reconstruction leaves the body floating above the floor or sinking into it. Of one corpus of humanoid motion taken from video, only about a quarter was left after it had been filtered for such faults, and in simulation a policy trained on this quarter did far better than one trained on the whole~\cite{phuma}. For manipulation, the movement of the hand need not be reconstructed at all if the person holds a gripper~\cite{umi} or wears a device~\cite{gen-1} that records its own path. Collections of such paths already run from 10{,}000 hours to more than half a million~\cite{rdt2,airoa-0,xiaomi-robotics-1,gen-1}.

Motion capture gives up the scale of video for precision. It locates the body far more exactly, but as a rule in a studio, since suits with inertial sensors, which work anywhere, drift over time~\cite{roetenberg-mvn,egolocate}. The collections behind today's humanoid controllers run from a few hours to several hundred~\cite{lafan1,amass,hiphi,sonic}, and most of them show the person alone, so that someone who lifts a crate appears as someone who lifts nothing, and the contact with the crate, which level~3 asks for, is missing. Among the collections that also track the objects, some hold between about ten hours and a little over a hundred~\cite{omomo,interact-hoi,gigahands,form-hoi,dexcanvas,hiphi}, while those made to study how people handle everyday things with one hand, with two or with the whole body seldom exceed twenty~\cite{dexycb,hoi4d,arctic,oakink2,hot3d,grab,behave}.

Generated motion promises hours of movement, with objects as well, that nobody has to record. Models trained on recordings described in words turn a sentence into movement~\cite{humanml3d,mdm}, and video models that are given a picture of a scene can show how its objects are handled~\cite{genhoi,grail}. From almost three hundred hours of generated motion, one humanoid learned to walk, sit, crawl and push a box~\cite{halo-apple}. Even this motion rested on recordings, for the generator had learned from hundreds of hours of motion capture~\cite{kimodo}, and the push itself was taken from the recording of a person. A model reproduces what it was trained on, so force is missing from its movements as it is from most recordings. The generated movements are also noisy and may distort the body~\cite{genmimic}.

Teleoperation takes another approach and records the robot instead of the person. Someone steers the robot while it works, through a headset or a camera~\cite{zhang-vr-teleop,open-teach,open-television,trill,omnih2o,clone,twist2,xr-teleoperate}, with a small copy of its arms~\cite{aloha,mobile-aloha,gello} or from a cockpit in which the operator wears such a copy~\cite{homie}. The robot may even be a simulated one, as when people wearing a data glove taught a simulated hand to open a door and to use a hammer~\cite{dapg}. In either case the translation takes place at once, and whatever is recorded has already been carried out by the robot itself. This is why such data are highly valued, although they are slow and costly to collect. Devices that do without the robot can still settle part of the translation before the recording begins, by making people take on some of the robot's limits while they work. They include hand-held grippers~\cite{demoat,dobb-e,umi}, an exoskeleton with the joints of the robot~\cite{airexo} and a headset that gives a warning whenever the robot could not follow~\cite{arcap}. The price is that people no longer move naturally, which matters little for picking up a cup but much for carrying a box up the stairs, where the whole body is at work. The gain is also limited to the part of the body that the device constrains. A recording of the whole body for a humanoid, made with a headset and two such grippers, still has to be translated like any other~\cite{humanoidumi}.

Teleoperation itself has a further advantage, as it leaves a trace of the force, although an indirect one. The operator, who seldom feels what the robot touches unless the device pushes back, as some gloves do~\cite{rid1418}, makes the robot press harder by steering its hand towards a point behind the surface, where the arm cannot follow. The pressure is therefore encoded in the gap between the commanded and the reached position, which looks like a tracking error and is easily discarded. What is lost with it can be seen in a robot arm that was taught to wipe a board. Trained on the positions that it had reached, the arm succeeded in 3 of 20 trials. It succeeded in 12 when trained on the commanded positions, and in 19 when the torques of its motors, which also contain the force, were added to the positions that it had reached~\cite{act-torque-proxy}. A hand-held gripper lacks even this trace, because it records where the tool went, not where the hand was pushing it~\cite{rid3899}.

\begin{table*}
\tablelayout
\setlength{\tablecontentwidth}{\dimexpr\textwidth-10\tabcolsep\relax}
\caption{The families of explicit methods, with the lines of the problem that define each of them. A single system may add a line or treat one as a penalty. Times are those reported in the papers. At 30 frames per second a method keeps pace with the motion if it needs less than 33\,ms per frame.}
\label{tab:explicit}
\centering
\begin{tabular}{@{}P{0.145\tablecontentwidth}P{0.125\tablecontentwidth}P{0.225\tablecontentwidth}P{0.075\tablecontentwidth}P{0.205\tablecontentwidth}P{0.225\tablecontentwidth}@{}}
\toprule
Family & Lines that define it & Representative works & Levels reached & Time & A new robot needs \\
\midrule
Kinematic mapping & \eqref{eq:like-motion}, \eqref{eq:kin} & Pollard et al.~\cite{pollard-2002}, DexPilot~\cite{dexpilot}, AnyTeleop~\cite{anyteleop}, H2O~\cite{h2o}, GMR~\cite{gmr} & 1 to 2 & 1 to 10\,ms per frame~\cite{gmr,anyteleop,geometric-retargeting} & model file, matched body parts, scale factors \\ \addlinespace[2pt]
Learned mapping & \eqref{eq:like-motion}, constraints only through training & NKN~\cite{villegas-nkn}, Aberman et al.~\cite{aberman-skeleton-aware}, ImitationNet~\cite{imitationnet}, NMR~\cite{nmr}, ReActor~\cite{reactor}, BeyondRetarget~\cite{beyondretarget} & 1 to 4 & about 10\,ms per frame or less~\cite{ikmr,reactor} & new training on paired or simulated motion \\ \addlinespace[2pt]
Contact-preserving mapping & \eqref{eq:like-motion}, \eqref{eq:kin}, \eqref{eq:contact} & Interaction mesh~\cite{interaction-mesh,imesh-humanoid}, OmniRetarget~\cite{omniretarget}, OTRetarget~\cite{otretarget}, MeshMimic~\cite{meshmimic}, HOI-Retarget~\cite{hoi-retarget}, BeyondContact~\cite{beyondcontact} & 3 to 4 & 20\,ms to 1\,s per frame~\cite{otretarget,phuma} & its surface, with matched regions \\ \addlinespace[2pt]
Dynamics by optimisation & \eqref{eq:like-motion}, \eqref{eq:kin} to~\eqref{eq:cone} & Otani and Bouyarmane~\cite{otani-adaptive}, DOC~\cite{doc-retargeting}, KDMR~\cite{kdmr}, SPARK~\cite{spark-retarget}, MorphMPC~\cite{rid770} & 4 & 13 to 28 times the length of the motion~\cite{doc-retargeting} & dynamics model, schedule of contacts \\ \addlinespace[2pt]
Dynamics by simulation & \eqref{eq:like-motion}, \eqref{eq:kin}, \eqref{eq:dyn}, \eqref{eq:cone}, often \eqref{eq:contact} & OmniTrack~\cite{omnitrack}, SUGAR~\cite{sugar}, SPIDER~\cite{spider}, ManipTrans~\cite{rid1634}, EgoEngine~\cite{egoengine}, Dexify~\cite{dexify} & 2 to 4 & 2 to 125 times the length of the motion~\cite{spider,dynaretarget} & simulation model, often a trained controller \\ \addlinespace[2pt]
Force-carrying mapping & \eqref{eq:like-motion}, part of~\eqref{eq:like-force} & Feel the Force~\cite{feel-the-force}, ReForce~\cite{reforce}, CARD~\cite{card}, Thor2~\cite{thor2}, He et al.~\cite{kt-wrench-retarget} & 1 to 4, with part of 5 & rarely reported & calibrated force or touch sensors, often a hand like the person's \\ \addlinespace[2pt]
Object- and tool-centred mapping & \eqref{eq:like-motion} for the object or the tool & UMI~\cite{umi}, Human2Sim2Robot~\cite{rid1411}, General Flow~\cite{rid2017}, Kallakuri~\cite{object-not-hand} & 1 to 3 & tens of milliseconds~\cite{object-not-hand} & reach, and often the same gripper or camera \\
\bottomrule
\end{tabular}
\end{table*}

\looseness=-1 Every one of these movements was produced by forces, yet, apart from this trace, a force enters a recording only if a sensor measures it, and a sensor that registers the contact may still miss the force. A thermal camera, for example, sees from the warmth left by a hand where an object was held~\cite{contactdb,contactpose}, but neither when nor how firmly. A glove with 548 sensors, by contrast, recorded the pressure over the whole hand, in such detail that objects could be told apart by the way in which a person held them~\cite{sundaram-glove-2019}. Sensors of this kind have since spread quickly. Grippers with tactile sensors, held by people or mounted on robots that people steer, have recorded more than 10{,}000 hours in one collection~\cite{tacclaw} and more than 30{,}000 in another, 5{,}000 of which are open to everyone~\cite{n0-foundation}, and gloves have added a few thousand~\cite{lingbot-touch,fact-egoforce,opentouch}. What all of these collections hold, however, is the touch of the fingers, and often only a signal of where and when something was touched. The shear force, which acts along the surface and carries the weight of a cup, is mostly missing, and in the largest of these collections it is estimated from images of the fingertip as it deforms~\cite{n0-foundation}.

The more completely the force is recorded, the smaller the collections become. The complete force under the feet, which force plates measure, is available for about sixty hours of movement in the largest collection~\cite{addbiomechanics-data} and for a few hundred trials in another~\cite{groundlink}. Forces in three directions at both hands, together with the motion of the whole body, have been recorded for only some twenty hours~\cite{thor2}. Simulation can add forces afterwards, and one collection has grown in this way from 70 hours of recorded manipulation to 7{,}000 hours with a force at every contact~\cite{dexcanvas}. Forces computed in this way would explain the movement, but they need not be those that the person used. None of these collections shows people at work with a measured force at every contact.

The first of the three expectations, that more data will make the translation unnecessary, therefore fails on what the data leave out. More recordings of movement will strengthen the lower levels but not bring the highest any closer. The builders of the collection with more than two million hours themselves name contact and force as what their gloves still miss and what ``cannot always be inferred from motion alone''~\cite{liber-0}. Force need not be recorded on the same scale, however, because even a small amount of it helps, and not every skill needs it. One humanoid, for example, pulled a loaded cart with a controller trained on only some twenty hours of movement with measured hand forces, beside more than twice as many without~\cite{thor2}. Which skills need it can be seen from GR00T~2, a general model for robots that draws its broad experience from some 400{,}000 hours of video. Only where the task depends on the force of the fingertips, as in slicing a banana or unscrewing a jar, is it also trained on recordings from an exoskeleton that measures this force, which it then predicts together with the motion~\cite{groot-2}. The skills that depend on force are therefore the ones to record together with it.

\section{Explicit Translation: Climbing the Levels}\label{sec:explicit}

Whatever a recording holds, a method has to turn it into something that the robot can do. An explicit method writes the result down as a motion of the robot, which can be checked against the five levels. Explicit methods fall into families that are best understood as a hierarchy, in which each adds what the one below leaves out. Copying the movement leaves the contacts in the wrong place, restoring them leaves motions that no motor could make, and making these feasible leaves open how hard to press. Table~\ref{tab:explicit} sums up the families, and this section follows them upwards before turning to one that starts from the task.

\subsection{Copying the Movement}\label{sec:kinematic}

The simplest translation keeps the motion term~\eqref{eq:like-motion} and the joint limits~\eqref{eq:kin} and sets everything else aside. It matches a few points of the two bodies and solves for the joints frame by frame, which is known as inverse kinematics. This takes only a few milliseconds and allowed a character to follow a performer live as early as 2000~\cite{choi-online-2000}. Humanoids learned in this way to gesture with their arms two decades ago~\cite{pollard-2002,dariush-asimo}, operators steer whole humanoids with it today~\cite{ishiguro-masterslave,twist}, and most of the large motion libraries behind current controllers are made with it~\cite{gmr,sonic,uh1-humanoid-x}. How closely the points have to match depends on the use. When a single arm is steered, its hand may deviate a little from the person's, so that the motion stays within what the arm can do~\cite{rakita-mimicry}. A robot hand, whose points are the fingertips seen from the palm~\cite{rohling-1993,dexpilot,anyteleop}, needs a tighter match. A pinch that does not quite close cannot hold an object, so good methods bring two fingertips into contact once they come close~\cite{dexpilot}. In a comparison of the common rules, a real robot hand could not pick up small screws without this step, and had trouble hooking the handle of a mug when the direction of the fingertips was ignored~\cite{dex-objectives}.

Much also depends on a step that seems harmless, the rescaling of the person to the size of the robot. People and robots differ not only in height but also in the proportions of trunk and limbs, and a rescaling that ignores this lets the feet slide or sink into the floor. The authors of the study with the two-minute dance traced many of the faults to the rescaling, and in their own version, from which the dance could be learned, each part of the body had a scale of its own~\cite{gmr}. A shorter leg also swings faster, so time has to be scaled with the body. A method that adjusted the tempo of a motion together with its size could hand it to four-legged robots of different sizes~\cite{stmr}.

The solver itself can be replaced by neural networks, which tolerate noisy input and need no correspondence written by hand. They began with animated characters and learned without a correct example, from the requirement that a motion carried to another body and back again should return unchanged~\cite{villegas-nkn}. Later ones treated the path of the body separately from its pose~\cite{pmnet}, reduced skeletons with different joints to a common one~\cite{aberman-skeleton-aware} and kept the arms of a wide-bodied character from passing through its trunk~\cite{r2et}. The same ideas then served the step from people to robots~\cite{imitationnet,nmr,ikmr,choi-nonparametric,yagi-unsupervised,rid1754}, and one method even starts from the video itself~\cite{beyondretarget}. The price is the guarantee that a solver gives. A solver keeps to the joint limits because they are written into it, whereas a neural network does so only as far as it has learned to, and has to be retrained for each robot.

Whether a solver or a neural network does the work, the less the robot resembles the person or the animal, the less of the posture there is to copy. Four-legged robots have learned to trot and to spin from dogs, whose feet and hips could still be matched with theirs~\cite{peng-animal-imitation}, and predictive controllers have taken over from animals the path of the trunk and the rhythm of the footfalls~\cite{kang-motion-matching,kang-nmpc}. Between a person and a body of another shape the match becomes looser. A person could animate characters that bear no resemblance to people after a few key poses of the two had been matched by hand~\cite{yamane-nonhumanoid}, and people have steered four-legged robots with their own bodies, through correspondences that were learned from examples~\cite{kim-quadruped-control} or, in simulation, left to emerge in training~\cite{crossloco}. When an operator in a motion capture suit steered a four-legged robot with an arm, the path of the hand was still copied, but a step merely set the direction and the speed of the robot~\cite{zhou-wearable-mocap}. As the bodies grow apart, what survives is thus the rhythm and the intention rather than the pose, a first sign that posture is not the most transferable part of a skill.

For all their differences, methods that copy nothing but the movement share a limitation. They account for the range of each joint, but not for the position of the step or the box.

\subsection{Keeping the Contacts}\label{sec:interaction}

When the translation leaves the stairs out of account, a robot with shorter legs that copies the person's stride puts its foot down short of the step and falls. The remedy is to translate the contacts together with the movement, and two early ideas showed how. One, from animation, preserves the spatial relations between bodies and things. Body parts, objects and partners are joined by a mesh, and a new character is fitted by deforming the mesh as little as possible~\cite{interaction-mesh}, so that hands that were close to a box stay close to it, whatever the length of the arms. The other, from humanoid robotics, preserves the sequence of the contacts and plans the movement between them anew. To perform a folk dance, the humanoid \mbox{HRP-2} recognised each footstep of the dancer and repeated it with its own legs, keeping the timing and the order in which the feet carried the weight~\cite{nakaoka-dances}.

Methods built on such ideas now serve whole scenes. The stairs, chairs and boxes of a scene can be reconstructed from a video~\cite{videomimic,meshmimic}, and two people can be translated at once, so that two robots, or a robot and a person, still meet where the two people met~\cite{rhythm,social-humanoid}. All of the methods of this kind add constraint~\eqref{eq:contact}, but they differ in what they preserve and in how strictly they do so. Some keep the distances between the surfaces of body and object~\cite{otretarget}, as the mesh did. OmniRetarget stretches such a mesh over the body, the object and the terrain, but holds the standing foot in place as a hard constraint~\cite{omniretarget}, and others tie every recorded contact to its place on the object~\cite{hoi-retarget}. The most ambitious methods preserve what a contact is for, such as supporting, pushing or grasping, and let it move to another place on a new body or a new object as long as it still serves that purpose~\cite{beyondcontact}.

Hands show both how much contact adds and how much it leaves open. In a grasp, the place where a finger touches the object matters more than the finger's pose. Some methods therefore carry the contact areas of the human grasp over to the robot hand~\cite{contact-transfer,contact-atlas-retargeting,morphometric-imitation} or keep the arrangement of fingers and object as a whole~\cite{toporetarget}, while another starts from the touch recorded by a glove, which shows where the fingers should make contact and how far they should press in~\cite{touchbridge}. Even contacts in the right places do not yet make a grasp. Robot hands that replayed the translated motions of a person's two hands in simulation hardly lifted the objects until a policy had been trained for each type of hand~\cite{dexmachina}. The same holds for the whole body. On the stairs a foot may stand squarely on the step while the body above it tips backwards. Geometry alone cannot tell whether a robot can hold what it touches or keep its balance.

\subsection{Obeying the Dynamics}\label{sec:grounding}

To answer both questions, physics has to enter the translation, and there are three ways of including it. The first uses it as a filter. A controller in simulation attempts every translated motion, and whatever it cannot follow is discarded~\cite{h2o,exbody2}. This is simple and robust, but it also discards the difficult motions, often the ones worth learning.

The second way uses physics as a corrector. A simulated robot follows the translated motion as well as it can, and what it actually did becomes the new reference~\cite{omnitrack,sugar,dexify,spider} or the example from which a faster translator learns~\cite{rid1145}. A controller trained on references of this kind kept a real humanoid moving for an hour without a break, through flips and cartwheels~\cite{omnitrack}. For hands, one policy may imitate the fingers while a second corrects it until the object moves as it should~\cite{rid1634}, or the simulation may begin with relaxed physics that is made stricter step by step~\cite{quasisim}. Corrected in simulation, even an ordinary video, in which hand and object are reconstructed only roughly, has been turned into motion that a robot hand can carry out~\cite{do-as-i-do,c2dex}. Yet physics alone does not protect the contacts. To satisfy it, the simulated robot may let go of the box or set its foot down beside the step. The methods that reach the fourth level are therefore those that preserve the contacts at the same time, and most of the systems that have recently reached it did so by correction.

The third way writes physics into the problem and solves for the movement and the forces at the contacts together~\cite{otani-adaptive,doc-retargeting,kdmr,spark-retarget,rid770}. It is the most faithful of the three, but it has to be told most in advance, with a good model of the robot and, as a rule, a schedule of the contacts. It also takes time, in one study 13 to 28 times as long as the motion itself~\cite{doc-retargeting}. Despite this cost it has a long history. It served first to make recorded movement physically plausible in animation~\cite{popovic-physically,dynamics-filter,tak-filter-2005} and then to let humanoids imitate people within their own limits~\cite{suleiman-imitation-2008,yamane-hodgins,zheng-yamane}, in one case in a recorded dance on a real robot~\cite{ramos-osid-2015}.

With physics and contacts kept together, by correction or by optimisation, the robot can carry the box up the stairs. The forces under its feet and between its palms and the box are then found by the simulator or the solver as well. One method even uses force plates, which measure how the person presses on the floor, but mainly to learn when the heel and the toe touch the ground, and then computes the forces afresh for the robot~\cite{kdmr}. The forces in the result are thus always the robot's own, and nothing in them reveals the force that the person applied.

\subsection{Carrying the Force}\label{sec:force-carrying}

The most direct way to preserve the person's force is to do without a translation, which is possible in two ways. In the first, the person takes hold of the robot and guides it through the task. The robot's own sensors then record position and force together~\cite{ravichandar-lfd-2020,rid3363}, or the person's touch on the arm shows how stiff it should be~\cite{kronander-compliant}. In the second, the person works through a copy of the robot's hand, which may be a tool with the same sensors~\cite{umi-ft,forcemimic,flore}, an exoskeleton~\cite{rid1414} or a twin device to which the robot is coupled in motion and in force~\cite{yokokura-motion-copying,adachi-bilateral}. Such a copy is the modern equivalent of the tongs of 1949, and it works well. A robot that had learned from demonstrations through such a twin completed a cooperative task in almost every trial with the force included and in about three out of five without it~\cite{rid3107}. Like the tongs, however, a copy works only as long as the two ends match, and its recordings do not serve a robot that is built differently.

To reach the fifth level, the force has to pass from the person's body to a different one, and for this it must be measured on the person. Early attempts read the activity of the muscles in the operator's arm. Muscles that work against each other stiffen a limb without moving it, and their signals can tell a robot how firmly to resist where the motion itself reveals nothing~\cite{ajoudani-teleimpedance}. In the last two years most systems have turned to gloves and tools that measure the contact itself~\cite{feel-the-force,grasp-like-humans,reforce,card,thor2}. Some need the instrument only to train a model, which then estimates the force, or at least the strength of a contact, from ordinary video~\cite{rid4302,rid4336}.

What should happen to a measured force on its way to the robot is still open, and the answers range from a literal copy to an abstract description (Table~\ref{tab:force}). The most literal gives person and robot the same sensor and lets the robot reproduce its reading~\cite{feel-the-force}. Others hand over the force in newtons~\cite{reforce}. This suits wiping a board better than holding a cup. Robot fingers more slippery than the person's need a firmer grip and may drop the cup at the person's force. Others again scale the load to what the robot can bear~\cite{thor2}, or use the relative strength with which the fingers press to decide which contacts matter most~\cite{card}. In the most abstract case the force itself is not handed on but describes the object. From the force and the moment with which a person had opened a door, one system derived the inertia and friction of the door, and from these an arm on four legs and an arm on a fixed base each calculated the force that it had to apply~\cite{forcetwin}. Each of these rules is sound within its own setting, but none passes on the grip margin of~\eqref{eq:margin}, which says where the person's squeeze lies between slipping and breaking the object and would therefore serve any hand.

For the feet the problem is simpler. A share of the weight means the same for every body, yet few systems have made use of this. An operator on a force plate has teleoperated a simulated biped, with the forces under the operator's feet scaled to the size and mass of the robot~\cite{ramos-bilateral-tro}, and later a real one, whose balance the operator could feel~\cite{ramos-bilateral-sr}. More recently the pressure of a person's feet on the floor was recorded together with the movement, and a simulated humanoid was rewarded in training for dividing its weight between its feet, first as the person had, later as suited it best~\cite{pressmimic}.

\begin{table*}
\tablelayout
\setlength{\tablecontentwidth}{\dimexpr\textwidth-4\tabcolsep\relax}
\caption{What becomes of touch or force measured on a person, with examples.}
\label{tab:force}
\centering
\begin{tabular}{@{}P{0.20\tablecontentwidth}P{0.55\tablecontentwidth}P{0.25\tablecontentwidth}@{}}
\toprule
What becomes of the force & Systems & What the next robot needs \\
\midrule
Read by the same sensor on person and robot & WT-UMI~\cite{wt-umi}, Feel the Force~\cite{feel-the-force}, Grasp Like Humans~\cite{grasp-like-humans}, OSMO~\cite{rid1676}, TacCap~\cite{rid1800}, DexViTac~\cite{rid3801}, MimicTouch~\cite{rid4411}, H$^2$-COMPACT~\cite{h2-compact} & the same sensor \\ \addlinespace[2pt]
Mapped from one sensor to another & TouchHub~\cite{touchhub}, TactAlign~\cite{rid1082}, TACROSS~\cite{rid1075}, UVTA~\cite{rid1186}, VisTacAlign~\cite{rid1211}, TacOT~\cite{rid1081}, FTP-1~\cite{rid3712}, UniTacHand~\cite{rid4515}, FACT~\cite{fact-egoforce}, Ego2Contact~\cite{ego2contact}, LingBot-Touch~\cite{lingbot-touch} & paired readings or a model of both sensors \\ \addlinespace[2pt]
Kept only as a contact & Touch2Robot~\cite{rid1145}, PanTact~\cite{rid4097}, BeyondRetarget~\cite{beyondretarget}, KDMR~\cite{kdmr} & every force chosen for it \\ \addlinespace[2pt]
Kept as a relative strength & CARD~\cite{card}, PressMimic~\cite{pressmimic}, RoboPaint~\cite{rid955}, DexTaG~\cite{rid305}, Ego2Real~\cite{rid361}, ConAct~\cite{rid4336}, TouchBridge~\cite{touchbridge} & the overall force chosen for it \\ \addlinespace[2pt]
Passed on in newtons, with or without the moment & ReForce~\cite{reforce}, TactiDex~\cite{rid1083}, WBI-Arena~\cite{thorarena}, Alyounes~et~al.~\cite{rid4951}, He~et~al.~\cite{kt-wrench-retarget}, VidForce~\cite{rid4302} & calibrated sensors and the same object \\ \addlinespace[2pt]
Scaled to the robot & Thor2~\cite{thor2}, Ramos and Kim~\cite{ramos-bilateral-tro}, Purushottam~et~al.~\cite{rid2291}, ImpedanceMimic~\cite{impedancemimic} & its mass and size \\ \addlinespace[2pt]
Turned into stiffness, or read from muscles & Wu and Billard~\cite{rid2773}, HI-ImpRSL~\cite{rid1544}, ForceBand~\cite{rid3868}, Hand2Robot~\cite{rid539}, Castellini~et~al.~\cite{rid5478} & a controller of impedance or force \\ \addlinespace[2pt]
Kept as a property of the object & Jain and Kemp~\cite{rid5495}, ForceTwin~\cite{forcetwin} & a force of its own, from the model of the object \\
\bottomrule
\end{tabular}
\end{table*}

Whether at the hands or at the feet, following the person's force does not by itself make a motion feasible. None of the systems for whole bodies that carry part of this force shows that the motion it hands on obeys the dynamics in full, as the fourth level demands. The methods that come closest to the fifth level are three recent ones for dexterous hands, which obey the dynamics, or at least the balance of static forces, and also follow part of what was measured, such as the pressure of each finger~\cite{rid305,rid1083,kt-wrench-retarget}. They still lack the margin and the complete force, of which their sensors measure only a part.

\subsection{Translating the Task Instead of the Posture}\label{sec:object-centred}

Almost all of the methods described so far begin with the body of the person, whereas another family reverses the order. It asks first what has to happen to the object and leaves the robot to find a posture of its own. In~\eqref{eq:motion}, only the path of the object or the tool is then given a weight. Robot learning has long described movements in this way, as attraction towards a goal or in relation to the objects involved~\cite{ijspeert-dmp,calinon-tp}. What is handed over may be the path of the object itself, which one robot arm and hand learned to reproduce from a single video~\cite{rid1411}, the path of a gripper that person and robot share~\cite{umi,rid2070}, or the places at which the object was touched~\cite{contactgrasp,rid1855}. The pose of the person's fingers is not needed for this and may even be a burden. A policy that followed the wrist and the object did worse with a further reward for matching the person's fingers, and the authors conclude that human finger movement is not suited to training a robot hand~\cite{obj-dex}.

On its own such a translation seldom reaches the higher levels, because the path of the box says nothing about joints or balance and leaves both to the robot. It does not even ensure that the robot can reach the contacts. According to one calculation, five different arms fixed at the edge of a table could reach between 3 and 70 per cent of the contacts that people had made in a set of videos~\cite{rid364}. A humanoid that is given no more than the path of its grippers also lacks a defined motion for the rest of its body. More of the person then has to be recorded, be it the pelvis and sometimes the feet~\cite{humi} or the point at which the person looks~\cite{hommi}, unless a model of human movement supplies the rest~\cite{wb-umi}. Leaving the body open is also a strength, however. A translation that hands over the task alone assumes nothing about the posture, and Section~\ref{sec:map} will show how widely the task can then be transferred.

The two starting points, the body and the object, each supply what the other lacks, and we regard their combination as the most promising direction. A method can first settle what has to move and where contact has to be made, as this family does, and then solve for a movement of the whole robot that keeps these contacts and obeys the dynamics, as the methods of the fourth level do. For the hand this has begun, with a method that follows the path of the object, reassigns the contacts of the human fingers to a hand with fewer, and verifies the result in simulation~\cite{rid770}. All that still separates this method from the fifth level is the person's force.

\section{Implicit Translation: Moved, Not Removed}\label{sec:implicit}

The explicit methods of the last section write the translation down. If a policy can learn what to keep, is this still necessary? Implicit methods output actions without a reference, and some of their authors say that retargeting is no longer needed. The systems for which this is claimed are among the most capable in the field, yet each of them still translates, only in another place (Table~\ref{tab:implicit}).

\subsection{Where the Translation Went}\label{sec:relocation}

The clearest case is SONIC, a controller for humanoids that reads human motion directly and is described as ``bypassing the need for explicit retargeting at runtime''~\cite{sonic}. At run time this is true, but only because the work was done beforehand. Two kinematic retargeters had translated the human motion into motion of the robot, and the controller learned to give both motions the same internal code. Of some 700 hours translated in this way, it was trained on the 611 that were left after the motions that the robot could not perform had been removed. RoboGhost, which turns language into movement and presents itself as free of retargeting, depends on earlier retargeting as well, having learned from another policy that had followed references written for the robot~\cite{roboghost}.

\begin{table*}
\tablelayout
\setlength{\tablecontentwidth}{\dimexpr\textwidth-6\tabcolsep\relax}
\caption{Where the translation takes place in implicit methods, and what it still needs there.}
\label{tab:implicit}
\centering
\begin{tabular}{@{}P{0.13\tablecontentwidth}P{0.34\tablecontentwidth}P{0.25\tablecontentwidth}P{0.28\tablecontentwidth}@{}}
\toprule
Place & How person and robot are matched & Examples & What is still needed \\
\midrule
In the data & the hand of the person is turned into a gripper pose or into the joints of a robot hand, and often the robot is drawn into the image & VideoDex~\cite{videodex}, Phantom~\cite{phantom}, EgoMimic~\cite{egomimic}, EgoZero~\cite{egozero}, UniDex~\cite{unidex}, EgoVLA~\cite{egovla}, EgoScale~\cite{egoscale}, GR00T~2~\cite{groot-2} & a calibrated camera and, in most cases, some demonstrations by the robot \\ \addlinespace[2pt]
On the object & the place where a person takes hold, or the path of points in the scene, is predicted from video and given to the robot as its goal & VRB~\cite{vrb}, ATM~\cite{atm}, Track2Act~\cite{track2act}, Im2Flow2Act~\cite{im2flow2act} & a grasp and a policy that moves the object along the path \\ \addlinespace[2pt]
In a plan & a person at the task is predicted or generated on video, and a second model turns this into motion of the robot & HOPMan~\cite{hopman}, Gen2Act~\cite{gen2act} & robot data from which the second model learns \\ \addlinespace[2pt]
In the reward & a measure of success, learned from videos of other bodies or taken from the motion of the object & DVD~\cite{dvd-rewards}, XIRL~\cite{xirl}, VIP~\cite{vip}, HuDOR~\cite{hudor} & trial and error by the robot itself \\ \addlinespace[2pt]
In a learned code & a code for what changes between two frames, whoever causes the change, or a loss that draws matching moments of the two bodies together & LAPA~\cite{lapa}, DreamDojo~\cite{dreamdojo}, XSkill~\cite{xskill}, MimicPlay~\cite{mimicplay} & robot data from which to learn what the code means \\ \addlinespace[2pt]
In a shared policy & one policy for all bodies, with separate layers for each or a common form of action, the person being one more body & HPT~\cite{hpt}, GR00T~N1~\cite{groot-n1}, Being-H0~\cite{being-h0}, Human Policy~\cite{human-policy}, $\pi_{0.5}$ with human data~\cite{pi-human-to-robot} & pretraining on many robots and scenes \\ \addlinespace[2pt]
In a controller & signals of human motion trained to agree with those of robot motion that was retargeted beforehand & SONIC~\cite{sonic}, RoboGhost~\cite{roboghost} & an explicit translation of the motions for training \\
\bottomrule
\end{tabular}
\end{table*}

In these two systems the controller has absorbed a translation that was made beforehand. In others the translation takes place in the data themselves, on the object, in a plan or in the reward. In the data, the recording of the person is brought closer to a recording of the robot before the robot learns from it. Some systems change the images, letting a neural network repaint the video so that a robot seems to do what the person did~\cite{avid,learning-by-watching}, or replacing the arm in the picture, even to pass a skill from one robot to another~\cite{mirage,rovi-aug}. Others change the actions, sometimes together with the images. They fit the movement of the person's hand to the robot, which then improves on it by practice~\cite{whirl} or with a few demonstrations of its own~\cite{videodex}, or they give every frame that shows a human hand the pose of a gripper~\cite{phantom,egozero} or the joint angles of a robot hand~\cite{unidex,hop-videos,egoscale}. On the object, what is handed over is no longer the movement but where the object is held or how it moves. A model predicts where a person would take hold~\cite{vrb} or how points in the scene will move~\cite{atm,track2act,im2flow2act}, and the robot has to achieve this with its own kinematics. For a plan, a person at the task is predicted or generated on video, and a second model turns this into motion of the robot~\cite{hopman,gen2act}. In the reward, finally, the two bodies are compared by the result, either with a measure of success that is learned from videos of people, so that it no longer matters who performs the task~\cite{dvd-rewards,xirl,vip}, or with a reward for moving the object as the person had moved it~\cite{hudor}.

Harder to find is a translation that the policy works out for itself, by bringing both bodies into a common description. This may be a code for whatever changes between two frames of a video, which a few recordings of a robot then connect to its commands~\cite{lapa,dreamdojo}, a space in which matching moments of the two bodies are drawn together~\cite{xskill}, or the path that the hand of either body traces in the image~\cite{motion-tracks}. Least visible is the translation in models that treat the person as one further robot~\cite{hpt,being-h0,human-policy,pi-human-to-robot} beside the many whose data have been brought together~\cite{open-x-embodiment,groot-n1}, and leave it to training to find how the bodies correspond. Only a model that takes over neither the movement nor its effect on the object, and learns no more than what matters in an image~\cite{r3m}, has nothing to translate. All other systems translate, and they differ in where this is done and how much of it can still be seen.

Even within a single system, the share of the translation that is left to the policy depends on the task, as GR00T~2 shows~\cite{groot-2}. For its broad pretraining, the poses of the hands seen in video are enough, and the rest is left to the policy. For laboratory work with five fingers, people wear a glove, and each recording is retargeted to a robot hand with 22 joints. Where force matters, they wear the exoskeleton of Section~\ref{sec:sources}, which measures the force at the fingertips and, as a copy of the robot's hand, settles part of the translation before the recording begins. The more exactly a skill has to be passed on, from the pose of a hand to its joints and its forces, the more of the translation is settled before the policy sees the data.

\subsection{What Human Data Bring}\label{sec:human-data}

As the translation remains, the value of human data depends on how well it is made, in the images, in the measured positions and in the labels. With videos of human hands, a robot arm did not succeed in a single trial until the person's arm had been removed from the images and a robot drawn in its place, after which it succeeded in most trials~\cite{phantom}. Another robot, which learned from nothing but recordings made with camera glasses, failed in every trial while the positions of the objects came from an estimate of depth, and succeeded in seven out of ten with positions triangulated as the camera moved~\cite{egozero}. As for the labels, EgoScale, a policy that went on improving with up to 20{,}000 hours of first-person video, learned best from the joints of a retargeted hand and poorly from the pose of the wrist alone~\cite{egoscale}.

Wrong labels can even do harm, as when recordings of two kinds are mixed as though they were the same. A hand-held gripper records where the hand went, whereas teleoperation records where the robot was told to go. The two nearly agree while the hand moves freely, but when it presses on something, the robot is told to go beyond the surface so that it presses too. When both kinds of demonstration were mixed under one label, a robot did worse in tasks with contact than with the hand-held data alone, and only a policy that kept the two apart came close to one taught by teleoperation throughout~\cite{rid3899}.

The effort of translating human data is repaid above all by their variety. Robot hands that had learned from people in many different places, together with a few recordings of their own, succeeded in 69 per cent of trials in places that they had never seen, nearly four times as often as without the human data~\cite{rid4413}. A whole humanoid, too, gained most where the surroundings were new~\cite{egohumanoid}. In both cases the movement of the people had been mapped to the robot beforehand. Without such a mapping, a model has to find the correspondence by itself, and for this it first needs broad experience. In a test with a large model, human recordings brought almost nothing until the model had seen many robots and scenes, after which it began to learn from them without being told how the two bodies correspond~\cite{pi-human-to-robot}. What such a model can work out is where the hand goes and what happens in the scene, but not how hard the hand presses, which the video does not show.

\subsection{Two Routes That Meet}\label{sec:route-choice}

The explicit and the implicit route are closer than their names suggest, and in several systems they already meet. In SONIC, EgoScale and GR00T~2 the translation is written down once, to label the data, and is then absorbed by a policy that no longer needs it at run time. This division of labour is sensible, but the policy inherits every gap in the translation. Labels that say nothing about contact or force teach nothing about either.

Which route should lead depends on what the robot has to learn. The implicit one is natural when the question is what to do and where to do it, and when there is plenty of robot data to combine with the human data. Its drawback lies less in its performance than in its opacity. If such a policy drops a cup, nothing in it says whether the recording, the translation or the learning was at fault, whereas a reference can be examined separately, even before the robot moves. The explicit route is therefore needed when a movement has to be checked in advance. It is also needed to prepare the motions from which a controller such as SONIC learns, and wherever contact and force decide the outcome. How high such a reference has to stand on the ladder depends on its use. In live teleoperation, where the operator corrects what goes wrong, a fast kinematic solver is enough. For a training library that is computed offline, a higher level is justified wherever the motion is difficult~\cite{gmr}.

\section{Where the Field Stands}\label{sec:map}

\begin{figure*}
\centering
\includegraphics[width=\textwidth]{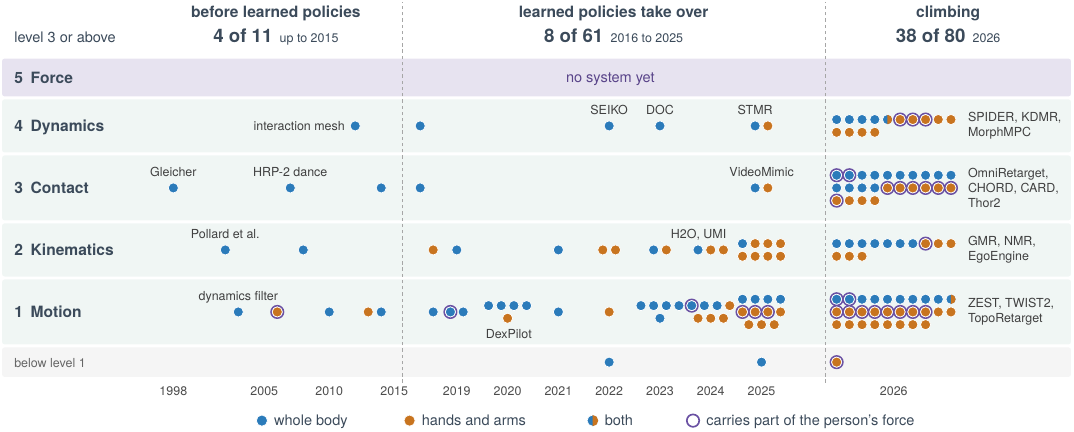}
\caption{For a decade few translations climbed to contact and balance, but almost half of those from 2026 do. Each dot is one of the 152 explicit systems of Table~\ref{tab:systems}. The numbers at the top give the share that stands on level~3 or above. The levels are cumulative, and a method that obeys the physics but leaves out the joint limits or the contacts, such as the dynamics filter, therefore stands low. A ring marks part of the person's force, measured or estimated. Within a year the order of the dots has no meaning.}
\label{fig:climb}
\end{figure*}

Explicit methods, unlike the implicit ones, leave a reference that can be graded. Each of them was proposed to solve a particular problem, which makes the direction of the field as a whole hard to see. We have therefore placed 152 of them side by side on the ladder, each at the level that its own paper shows for the motion it hands on (Fig.~\ref{fig:climb}, Table~\ref{tab:systems} and the Appendix). The share of systems on the third level or above shows how common it was in each period to keep the contacts. For a decade it stayed low, and then it rose within a single year.

\subsection{A Late Climb}\label{sec:climb}

Before that decade, some of the earliest systems had stood surprisingly high. The work that gave retargeting its name already held the feet of its characters to the floor~\cite{gleicher-retargeting}, \mbox{HRP-2} performed its dance on footsteps of its own~\cite{nakaoka-dances}, and by 2012 the interaction mesh had been joined with a condition for balance~\cite{imesh-humanoid}. These systems had to be accurate. A viewer notices at once when a foot slides, and a robot that only plays back a motion falls when its foot is misplaced.

With the arrival of learning this accuracy no longer seemed necessary, and most new systems settled on the lower levels. In 2018 DeepMimic showed that a simulated character can learn a backflip by following a single clip~\cite{deepmimic}. Within a few years the method was extended from one clip to whole collections of motion~\cite{phc} and from characters to real humanoids~\cite{h2o,exbody,bfm-zero}. For these learners the translated motion is only a target. The policy is rewarded for coming close to it, and a detail that cannot be followed costs a little reward and is ignored. The translation no longer had to be exact, provided that it was available in quantity, and a kinematic solver could deliver thousands of motions within a day. In the ten years up to 2025, only eight of 61 systems reached the third level.

Details could be ignored, but whole motions that a robot could not follow were mostly left out, as the papers report in a sentence or two (Table~\ref{tab:learners}). One system started from about 13{,}000 recorded motions and trained on some 8{,}500, leaving out those that were unsafe or could not be imitated even by a simulated body~\cite{h2o}. Another removed whatever a first policy had failed to follow~\cite{gmt}, and a third excluded whole kinds of movement by keyword, from climbing a ladder to sitting down~\cite{exbody}. A skill that is left out in this way is lost, and it is often one that depends on contact, because a person who climbs, sits or lifts touches more than the floor. Other systems hand the motions on as they are, follow them only loosely and let the policy drift from the recorded path~\cite{beyondmimic,zest}. Neither practice repairs the translation, and few systems corrected the motions before the final policy learned from them~\cite{sfv,intermimic,kungfubot}.

\begin{table*}
\tablelayout
\setlength{\tablecontentwidth}{\dimexpr\textwidth-6\tabcolsep\relax}
\caption{The 152 explicit systems of Fig.~\ref{fig:climb} by the highest level that their references reach. An asterisk marks those that pass on part of the person's force, measured or estimated, a dagger those that serve whole bodies and hands. Years are those of the works cited. No system reaches the fifth level.}
\label{tab:systems}
\centering
\begin{tabular}{@{}P{0.095\tablecontentwidth}P{0.03\tablecontentwidth}P{0.4375\tablecontentwidth}P{0.4375\tablecontentwidth}@{}}
\toprule
Level & & Whole body & Hands and arms \\
\midrule
4 Dynamics & 20 & \textbf{2012}~Interaction mesh~\cite{imesh-humanoid}; \textbf{2017}~Otani and Bouyarmane~\cite{otani-adaptive}; \textbf{2022}~SEIKO~\cite{seiko-multicontact-retargeting}; \textbf{2023}~DOC~\cite{doc-retargeting}; \textbf{2025}~STMR~\cite{stmr}; \textbf{2026}~BeyondRetarget~\cite{beyondretarget}, KDMR~\cite{kdmr}, SPARK~\cite{spark-retarget}, SPIDER$^{\dagger}$~\cite{spider}, SUGAR~\cite{sugar} & \textbf{2025}~ManipTrans~\cite{rid1634}; \textbf{2026}~C2Dex~\cite{c2dex}, Dexify~\cite{dexify}, DexTaG$^{\ast}$~\cite{rid305}, He~et~al.$^{\ast}$~\cite{kt-wrench-retarget}, ImPress~\cite{impress}, MorphMPC~\cite{rid770}, Morphometric Imitation~\cite{morphometric-imitation}, TactiDex$^{\ast}$~\cite{rid1083}, Touch2Robot~\cite{rid1145} \\ \addlinespace[2.5pt]
3 Contact & 30 & \textbf{1998}~Gleicher~\cite{gleicher-retargeting}; \textbf{2007}~HRP-2~dance~\cite{nakaoka-dances}; \textbf{2014}~Koenemann et~al.~\cite{koenemann-imitation}; \textbf{2017}~Ayusawa and Yoshida~\cite{ayusawa-morphing}; \textbf{2025}~VideoMimic~\cite{videomimic}; \textbf{2026}~BeyondContact~\cite{beyondcontact}, HOI-Retarget~\cite{hoi-retarget}, Human2Humanoid~\cite{h2h-cyclegan}, MeshMimic~\cite{meshmimic}, OmniRetarget~\cite{omniretarget}, OTRetarget~\cite{otretarget}, PanTact~\cite{rid4097}, PhySINK~\cite{phuma}, ReActor~\cite{reactor}, Rhythm~\cite{rhythm}, Social~Humanoid~\cite{social-humanoid}, Thor2$^{\ast}$~\cite{thor2}, UMR~\cite{umr}, WT-UMI$^{\ast}$~\cite{wt-umi} & \textbf{2025}~Lakshmipathy et~al.~\cite{contact-atlas-retargeting}; \textbf{2026}~CARD$^{\ast}$~\cite{card}, CHORD~\cite{chord}, ConAct$^{\ast}$~\cite{rid4336}, DexMachina~\cite{dexmachina}, Ego2Real$^{\ast}$~\cite{rid361}, Ego2X$^{\ast}$~\cite{rid364}, Hand2Robot$^{\ast}$~\cite{rid539}, Kallakuri~\cite{object-not-hand}, ReForce$^{\ast}$~\cite{reforce}, TouchBridge$^{\ast}$~\cite{touchbridge} \\ \addlinespace[2.5pt]
2 Kinematics & 33 & \textbf{2002}~Pollard~et~al.~\cite{pollard-2002}; \textbf{2008}~Dariush~et~al.~\cite{dariush-asimo}; \textbf{2019}~Penco et~al., Darvish et~al.~\cite{penco-retargeting,darvish-geometric}; \textbf{2021}~S3LE~\cite{choi-safety}; \textbf{2023}~Zhang~et~al.~\cite{zhang-multicharacter}; \textbf{2024}~H2O~\cite{h2o}; \textbf{2025}~Stability-aware~\cite{stability-aware-retargeting}; \textbf{2026}~DynaRetarget~\cite{dynaretarget}, GMR~\cite{gmr}, HuMI~\cite{humi}, NMR~\cite{nmr}, OmniTrack~\cite{omnitrack}, PhyRes~\cite{phyres}, X-OP~\cite{x-op} & \textbf{2018}~Antotsiou et~al.~\cite{antotsiou-hand}; \textbf{2022}~Qin~et~al.~\cite{one-to-multiple-hands}, Robotic Telekinesis~\cite{robotic-telekinesis}; \textbf{2023}~AnyTeleop~\cite{anyteleop}; \textbf{2024}~QuasiSim~\cite{quasisim}, UMI~\cite{umi}; \textbf{2025}~AirExo-2~\cite{airexo-2}, DexUMI~\cite{dexumi}, ExoStart~\cite{exostart}, GeoRT~\cite{geometric-retargeting}, LEGATO~\cite{rid2070}, NimbRo~Avatar~\cite{nimbro-avatar,nimbro-xprize}, ViViDex~\cite{vividex}; \textbf{2026}~Do~As I Do~\cite{do-as-i-do}, Ego2Robot~\cite{rid362}, EgoEngine~\cite{egoengine}, EgoInfinity~\cite{egoinfinity}, TACROSS~\cite{rid1075}, UVTA$^{\ast}$~\cite{rid1186} \\ \addlinespace[2.5pt]
1 Motion & 66 & \textbf{2003}~Dynamics~filter~\cite{dynamics-filter}; \textbf{2010}~Yamane~et~al.~\cite{yamane-nonhumanoid}; \textbf{2014}~Master Motor Map~\cite{mmm-2014}; \textbf{2018}~NKN~\cite{villegas-nkn}; \textbf{2019}~PMnet~\cite{pmnet}, Ramos~and Kim$^{\ast}$~\cite{ramos-bilateral-tro,ramos-bilateral-sr}; \textbf{2020}~Aberman~et~al.~\cite{aberman-skeleton-aware}, Choi~et~al.~\cite{choi-nonparametric}, Peng~et~al.~\cite{peng-animal-imitation}, TABLIS~\cite{tablis}; \textbf{2021}~Villegas~et~al.~\cite{villegas-contact-aware}; \textbf{2023}~ACE~\cite{ace-retargeting}, ImitationNet~\cite{imitationnet}, PHC~\cite{phc}, R2ET~\cite{r2et}, SLoMo~\cite{rid2413}; \textbf{2024}~OKAMI~\cite{okami}, Purushottam et~al.$^{\ast}$~\cite{rid2291}, Yagi~et~al.~\cite{yagi-unsupervised}; \textbf{2025}~GenMimic~\cite{genmimic}, Humanoid-X~\cite{uh1-humanoid-x}, IKMR~\cite{ikmr}, ReConForM~\cite{reconform}; \textbf{2026}~FLoRe$^{\ast}$~\cite{flore}, HumanX~\cite{humanx}, ImpedanceMimic$^{\ast}$~\cite{impedancemimic}, Pro-HOI~\cite{pro-hoi}, SceneBot~\cite{scenebot}, TAMR~\cite{wheeled-humanoid-retargeting}, TWIST and TWIST2~\cite{twist,twist2}, WB-UMI~\cite{wb-umi}, Yan~et~al.$^{\dagger}$~\cite{unified-latent-xemb}, ZEST~\cite{zest} & \textbf{2006}~Kry~and Pai$^{\ast}$~\cite{kry-interaction-2006}; \textbf{2013}~Gioioso~et~al.~\cite{gioioso-synergies-2013}; \textbf{2020}~DexPilot~\cite{dexpilot}; \textbf{2022}~DexMV~\cite{dexmv}; \textbf{2024}~Chen~et~al.~\cite{obj-dex}, General~Flow~\cite{rid2017}, MimicTouch~\cite{rid4411}, XR-Teleoperate~\cite{xr-teleoperate}; \textbf{2025}~Bunny-VisionPro~\cite{bunny-visionpro}, DexTrack~\cite{dextrack}, Feel~the Force$^{\ast}$~\cite{feel-the-force}, ForceMimic$^{\ast}$~\cite{forcemimic}, Grasp Like Humans$^{\ast}$~\cite{grasp-like-humans}, Human2Sim2Robot~\cite{rid1411}, VidBot~\cite{rid1855}; \textbf{2026}~DexImit~\cite{deximit}, DEXOP~\cite{rid1414}, DexViTac~\cite{rid3801}, FACT$^{\ast}$~\cite{fact-egoforce}, ForceBand$^{\ast}$~\cite{rid3868}, HI-ImpRSL$^{\ast}$~\cite{rid1544}, HumanEgo~\cite{humanego}, Lakshmipathy et~al.$^{\ast}$~\cite{rid554}, OSMO~\cite{rid1676}, RoboPaint$^{\ast}$~\cite{rid955}, TacOT~\cite{rid1081}, TactAlign~\cite{rid1082}, TopoRetarget~\cite{toporetarget}, TouchHub$^{\ast}$~\cite{touchhub}, UMI-FT$^{\ast}$~\cite{umi-ft}, VideoManip~\cite{rgb-human-dex}, VidForce$^{\ast}$~\cite{rid4302}, VisTacAlign~\cite{rid1211} \\ \addlinespace[2.5pt]
 Below 1 & 3 & \textbf{2022}~Kim~et~al.~\cite{kim-quadruped-control}; \textbf{2025}~HDMI~\cite{hdmi} & \textbf{2026}~ForceTwin$^{\ast}$~\cite{forcetwin} \\
\bottomrule
\end{tabular}
\end{table*}

\begin{table*}
\tablelayout
\setlength{\tablecontentwidth}{\dimexpr\textwidth-4\tabcolsep\relax}
\caption{What learners of human motion do with the motions that their robot cannot follow, and, where it was measured, the effect of this treatment alone.}
\label{tab:learners}
\centering
\begin{tabular}{@{}P{0.265\tablecontentwidth}P{0.235\tablecontentwidth}P{0.50\tablecontentwidth}@{}}
\toprule
Learner & What it learns from & What is left out, repaired or tolerated \\
\midrule
\multicolumn{3}{@{}l}{\emph{Left out of the training}}\\ \addlinespace[0.6pt]
PHC~\cite{phc}, PULSE~\cite{pulse}, MaskedMimic~\cite{maskedmimic}, UniTracker~\cite{unitracker} & 11{,}313 sequences of motion capture (PHC, PULSE) & sequences in which a person sits on or climbs something that was not recorded, floats or sinks into the ground \\ \addlinespace[1.2pt]
H2O~\cite{h2o}, OmniH2O~\cite{omnih2o}, HOVER~\cite{hover} & some 8{,}500 of about 13{,}000 sequences (H2O) & about 3{,}000 that were unsafe and 1{,}500 that a body in simulation could not imitate, and leaving them out raised success in simulation from 68 to 73\% (H2O) \\ \addlinespace[1.2pt]
ExBody~\cite{exbody}, GMT~\cite{gmt} & 3.7 and 33 hours after the selection & whole kinds of movement, from climbing a ladder to sitting down (ExBody), or whatever a first policy failed to follow (GMT) \\ \addlinespace[1.2pt]
ExBody2~\cite{exbody2} & 1{,}919 sequences & motions on which a first policy erred most, and leaving them out lowered the error of the joints on the real robot from 0.14 to 0.11~rad \\ \addlinespace[1.2pt]
TWIST~\cite{twist}, AnyTrack~\cite{anytrack}, SONIC~\cite{sonic} & 42 hours (TWIST) to 611 hours (SONIC) & motions that the robot cannot carry out, such as climbing stairs (TWIST, SONIC) or sitting (SONIC) \\ \addlinespace[1.2pt]
Radosavovic et al.~\cite{humanoid-next-token} & about 4{,}000 recordings & all but the thousand or so in which people stood, walked or ran \\ \addlinespace[1.2pt]
ASAP~\cite{asap} & motions reconstructed from video & motions that a body in simulation could not imitate \\
\midrule
\multicolumn{3}{@{}l}{\emph{Repaired before the final policy learns}}\\ \addlinespace[0.6pt]
SFV~\cite{sfv} & one video for each skill & poses of single frames made to agree over the whole clip, which raised the score for a front flip in simulation from 0.40 to 0.71 \\ \addlinespace[1.2pt]
InterMimic~\cite{intermimic} & about ten hours of people with objects & contacts corrected by other policies in simulation, which raised success there from 24 to 72\% \\ \addlinespace[1.2pt]
KungfuBot~\cite{kungfubot}, HuB~\cite{hub-balance} & single motions & floating feet set on the ground (KungfuBot), the standing foot held still (HuB) \\ \addlinespace[1.2pt]
AMO~\cite{amo} & motion capture of the arms, random commands for the trunk & motion of the legs computed so that the balance is kept \\
\midrule
\multicolumn{3}{@{}l}{\emph{Handed on as they are and followed loosely}}\\ \addlinespace[0.6pt]
DeepMimic~\cite{deepmimic}, AMP~\cite{amp}, ASE~\cite{ase} & from one clip for each skill to 187 clips & nothing removed, and AMP and ASE reward the manner of the movement instead of the pose of every moment \\ \addlinespace[1.2pt]
BeyondMimic~\cite{beyondmimic}, ZEST~\cite{zest} & motion capture, for ZEST also video and animation & drift from the path is allowed and passages that fail are practised more often (BeyondMimic), jitter and sliding feet are kept (ZEST) \\ \addlinespace[1.2pt]
ResMimic~\cite{resmimic} & four tasks with objects & penetrations kept, while virtual forces hold the object at the beginning of training \\
\bottomrule
\end{tabular}
\end{table*}

In 2026 the direction changed, and almost half of the systems of that year stand on the third or fourth level. Two developments contributed. Robots were now expected to handle objects, where a hand that misses the box by two centimetres fails, and simulators that run on graphics processors had made physics cheap enough to correct every motion of a large collection. The change is not confined to one kind of robot. For whole bodies the share on the upper levels rose from less than one in five to more than one in two, and for hands, where the climb was steepest, from one in fourteen to more than two in five. With physics this cheap, the care that animation and humanoid robotics once spent on one dance can now be given to whole collections.

\subsection{An Empty Level}\label{sec:empty}

The climb has so far stopped short of the fifth level, which asks for the person's force at every contact. Thirty of the 152 pass on some part of this force, such as the pressure of the fingertips, the load on a tool or the push of the feet against the floor, whether a sensor measured it or a model estimated it from a recording. Four out of five of these were built for hands, mostly for a hand on a fixed arm with a table in front of it, where balance can be taken for granted. Of the systems that translate the movement of a whole body, only six carry any of this force, and none of them has reached the fourth level, which includes balance.

Behind this division between force and balance stand two communities that have had little reason to meet. One comes from touch and manipulation and asks what the fingers feel. The other comes from animation and whole-body control and asks how the body moves, and seldom how hard the person pressed, although nothing moves a body except gravity and the forces at its contacts. A person who carries a box up the stairs needs both force and balance, and so does a nurse who helps a patient out of bed. Humanoids are being built for such tasks, and the system that comes closest to joining the two is a humanoid that inherits the motion of the whole body together with the forces at both hands~\cite{thor2}, though without the load on each foot.

\subsection{The Task Travels, the Posture Stays}\label{sec:travel}

\begin{table*}
\tablelayout
\setlength{\tablecontentwidth}{\dimexpr\textwidth-6\tabcolsep\relax}
\caption{Systems that were tried, with measured results, on a robot with another kind of base or hand, 63 in all. The kind of base is that of the robot as it was built, whether or not it moved. An arrow leads from the robot for which the system was built to the one that it reached, and rows without an arrow name robots that were served side by side.}
\label{tab:reached}
\centering
\begin{tabular}{@{}P{0.145\tablecontentwidth}P{0.22\tablecontentwidth}P{0.325\tablecontentwidth}P{0.31\tablecontentwidth}@{}}
\toprule
System & What was carried across & Robots & Result \\
\midrule
\multicolumn{4}{@{}l}{\emph{On real robots, with nothing learned for the new robot}}\\ \addlinespace[0.6pt]
UMI-on-Air~\cite{rid3732} & path of a hand-held gripper & hand-held gripper $\to$ flying robot with an arm & 12 of 13 trials over three tasks \\ \addlinespace[1.2pt]
VISTA~\cite{vista-umi} & path of a hand-held gripper & two fixed arms $\to$ two arms on wheels & 75\% of 20 trials, 65\% on the first robot \\ \addlinespace[1.2pt]
YUBI~\cite{rid6163} & path of a gripper on the fingers & two fixed arms $\to$ semi-humanoid & 11 of 20 trials on one task, 2 of 20 on another \\ \addlinespace[1.2pt]
HUG~\cite{rid574} & pose of a grasping hand, from a model of human grasps & fixed arm $\to$ arm on wheels, five-fingered hands & 62\% of 300 grasps, 67\% on the first robot \\ \addlinespace[1.2pt]
VidBot~\cite{rid1855} & contacts and paths, from video & simulated arm $\to$ arms on wheels and on legs & 80\% of 55 trials, both robots together \\ \addlinespace[1.2pt]
Actron3D~\cite{rid6435} & contacts and paths, from video & simulated arm $\to$ arm on wheels & 76\% of 50 trials, 91\% in simulation \\ \addlinespace[1.2pt]
Co-World Model~\cite{rid203} & learned code of the motion of wrist, fingers and object & simulated arm with a gripper $\to$ humanoid and fixed arm, each with a dexterous hand & 50 and 46 of 75 trials over five tasks \\ \addlinespace[1.2pt]
ForceTwin~\cite{forcetwin} & force and moment, as a model of the object & fixed arm and arm on four legs & 87\% of the goal reached, 57\% from movement alone \\
\midrule
\multicolumn{4}{@{}l}{\emph{On real robots, with the policy or model of the task unchanged and only a controller or a grasp model trained in simulation for the new robot}}\\ \addlinespace[0.6pt]
UMI on Legs~\cite{rid4395} & path of a hand-held gripper & fixed arm $\to$ arm on four legs & 85\% of 20 trials with motion capture, 80\% with a phone \\ \addlinespace[1.2pt]
Human2Any~\cite{rid585} & motion of the grasped object & arm with gripper $\to$ two arms with hands & 6 and 7 of 10 trials on two tasks \\ \addlinespace[1.2pt]
LUCID~\cite{rid3839} & motion of object and palm & four-fingered hand $\to$ gripper & 19 of 30 trials on two tasks, the same as with the hand \\
\midrule
\multicolumn{4}{@{}l}{\emph{In simulation, with nothing learned for the new robot}}\\ \addlinespace[0.6pt]
LEGATO~\cite{rid2070} & path of a hand-held gripper & free gripper $\to$ humanoid, arms on a table, legs and wheels & on average 10.5 to 28.9\% better than three baselines \\ \addlinespace[1.2pt]
Ego2Robot~\cite{rid362} & change of state of the object & gripper $\to$ four-fingered hand & 30 and 15 of 64 paths on two arms, 13 and 0 before the grasp was refitted \\ \addlinespace[1.2pt]
GenHand~\cite{rid497} & regions of contact, static grasps & a gripper and three hands & 3 to 63\% (gripper) and 8 to 79\% (hands), depending on friction \\ \addlinespace[1.2pt]
ImPress~\cite{impress} & contacts and object motion, with the pose of the hand as a first guess & a gripper and two hands & 88\% (gripper), 55 and 74\% (hands), eight tasks \\ \addlinespace[1.2pt]
MorphMPC~\cite{rid770} & path of the object and contacts of the fingertips, assigned anew & four-fingered hand $\to$ gripper & 92\% of trials over twelve tasks \\ \addlinespace[1.2pt]
DexLatent\-World~\cite{rid296} & learned code of the motion of hand and object & arm with a five-fingered hand $\to$ gripper or wiping tool on a fixed arm & 50 to 100\% of ten trials on each of four tasks, 86\% of 50 real trials on the first robot \\
\midrule
\multicolumn{4}{@{}l}{\emph{On real robots or in simulation, with a policy trained or adapted for the new robot}}\\ \addlinespace[0.6pt]
26 systems & pose of the body or of the fingers, alone or with more & \multicolumn{2}{P{\dimexpr0.635\tablecontentwidth+2\tabcolsep\relax}@{}}{another kind of base~\cite{chord,egoscale,rid1069,rid1640,rid1911,rid2033,rid288,rid367,rid3842,rid584,riemann-1}, of hand~\cite{open-television,rid1263,rid1574,rid1695,rid1842,rid2550,rid866,rid947}, of both~\cite{rid379,rid4361,rid495,rid683,rid689,rid756,rid991}} \\ \addlinespace[1.2pt]
20 systems & the task alone, as the path of a tool or an object & \multicolumn{2}{P{\dimexpr0.635\tablecontentwidth+2\tabcolsep\relax}@{}}{another kind of base~\cite{hyvla-0-5,rid1874,rid3208,rid3778,rid3840,rid4331,rid4354,rid4831,rid6139,vrb}, of hand~\cite{rid1149,rid1206,rid1226,rid372,rid524,rid682}, of both~\cite{rid344,rid3745,rid4363,rid822}} \\
\bottomrule
\end{tabular}
\end{table*}

The systems built so far also give an answer to the second expectation, that a human-like body will make the translation unnecessary. A body like ours does make the posture easier to pass on, yet even a humanoid needs a translation. Its proportions and joints still differ from ours and its motors have limits, and most of the systems for whole bodies in Fig.~\ref{fig:climb} were made precisely for humanoids. The idea behind the expectation, that a skill is carried by the likeness of the two bodies, can be tested as well, by trying what was translated for one robot on a robot of another kind. If likeness carried the skill, it would be lost on a second robot with another kind of base or hand, such as legs or wheels instead of a fixed base, or two fingers instead of five.

We know of 63 systems that have been put to this test with measured results (Table~\ref{tab:reached}). In 46 of them a policy was trained or adapted for the new robot, and its success then shows what the robot has learned as well as what was handed on. The clearest sign that the skill itself has been transferred is that the new robot needs no training of its own. This was so in 14 systems, eight of them on real hardware. In three more only a controller or a model of grasps was trained, while the policy for the task stayed as it was.

\looseness=1 The transfer in the 14 systems took several forms. The path of a gripper that a person had held in the hand has guided a flying robot~\cite{rid3732}. Points of contact read from video have served an arm on wheels and an arm on legs~\cite{rid1855}, and the resistance of a door, after it had been measured, told two very different robots what force to apply~\cite{forcetwin}. In 11 of the 14 systems, as in these examples, what passed to the new robot described the interaction with a tool or an object and not the body of the person. Two systems handed on a learned code for the movement of hand and object~\cite{rid203,rid296}, and one the pose of a grasping hand, which passed to a robot with another base but again with five fingers~\cite{rid574}. In none of the 14, then, did a robot take over the posture of a body or a hand of another kind, whereas 26 of the 46 that trained or adapted a policy had handed on the pose of the body or of the fingers. Between bodies of the same kind, posture too has been passed on without new training, from one humanoid to the next~\cite{zero-tracker}, from a person's hand to two different robot hands with five fingers~\cite{rid2460}, or from simulated four-legged robots of many builds to three real ones new to the controller~\cite{feng-genloco-2022}.

\begin{figure*}
\centering
\includegraphics[width=\textwidth]{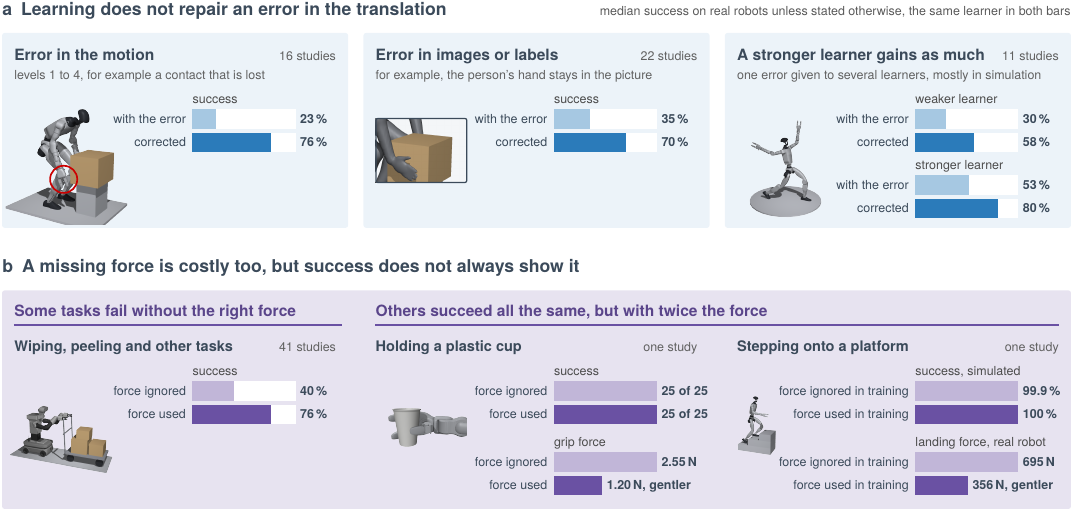}
\caption{What a wrong translation and a missing force cost. (a) Success with an error in the translation and after its correction. On the right are studies that gave the same error to several learners, with the learner that coped worst with it (weaker) and the one that coped best (stronger). (b) Success where force or touch was ignored and where it was used, and two studies with the same success but twice the force~\cite{glove-force-transfer,tactilestep}. Medians are taken over the studies of Table~\ref{tab:comparisons}, in which only the translation or only the use of force was changed. As authors tend to publish the changes that helped, the medians show what a good correction can achieve. The grip force was estimated from the motor currents of the robot hand, and the landing force was measured by pressure insoles under the feet of the real robot.}
\label{fig:effect}
\end{figure*}

It is easy to see why the task passes to robots of another kind without new training and the posture does not. When only the base changes, the contact between the gripper and the object stays as it was, and the path of the gripper still describes the task. When the hand changes, its contacts change with it, but the path of the object and the purpose of each contact remain. A posture, by contrast, describes the body itself and depends on its base, its hands and the proportions of its limbs. The 14 systems all handle objects, but for walking, too, there is a first sign that the task can be transferred. Videos of people on their way through a city have taught a four-legged robot where to go, once six hours recorded on the robot itself had been added~\cite{citywalker}, and here too a path was transferred, this time that of the body.

That the posture stays behind changes the case for humanoids. They are often justified by the human data that a human-like body is supposed to use directly~\cite{humanplus}, but the data that transfer most widely are those that say least about the body. In a world whose stairs, doors and tools were made for it, a human-like body remains worth having, even if it is not what carries a skill from one robot to the next. The levels themselves point to what does. The joint limits of the second level, the reach of the limbs and the balance of the fourth belong to one robot, whereas what moves, what each contact is for and how firmly it presses, by the measure that suits its purpose, belong to the task and can be kept. A skill recorded in these terms, as an interaction between a person and the world, would still have to be translated for every robot, though it would never have to be recorded again.

\section{Does a Better Translation Matter?}\label{sec:consumers}

One expectation remains to be examined, that a strong learner repairs whatever the translation got wrong. If it did, the effort of reaching the higher levels would be unnecessary. The question can be settled by the many studies that changed the translation or the use of force, left the learner and everything else as they were, and compared the success of the robot, or of a simulated body, with and without the change (Fig.~\ref{fig:effect}, Table~\ref{tab:comparisons} and the Appendix).

\subsection{Learning Inherits the Error}\label{sec:fixed-consumer}

Some of these studies compared a translation that broke one of the first four levels with a corrected one. The hands, for instance, had been measured wrongly, the left and right sides of the skeleton had been exchanged, the feet stood below the floor or the object slipped through the fingers. In the typical study on a real robot, a learner that was given such an error succeeded in little more than one trial in five, whereas the same learner succeeded in three out of four after the error had been corrected (Fig.~\ref{fig:effect}a). Two robot hands, for example, succeeded with scissors or a screwdriver in 7 of 30 trials when the mapping repaired the contact with the tool only at the end, and in 28 when it kept the contact throughout~\cite{rid19}. The corrections helped at every level, in simulation as well as on real robots. They also helped where the error lay not in the motion but in the images or labels from which the policy learned, as when the person's arm was visible in place of the robot's~\cite{phantom} or the actions kept the person's pace~\cite{human-policy}.

The effect is also large where a simulator does the correcting. A simulated person who learned to lift and carry from recordings of people with objects could repeat 24 per cent of them. The same learner reached 72 per cent after other policies had repeated the recordings in simulation and so corrected the contacts~\cite{intermimic}. Similarly, a robot hand that learned from recordings made with camera glasses succeeded in 5 per cent of its trials with the retargeted movement, and in 51 per cent once this had been made executable in simulation~\cite{egoengine}.

In all of these studies the correction was made for the learner and not by it, even where, as with the simulated person, other policies had carried it out. If a strong learner could make it for itself, the same correction should be worth much to a weak learner and little to a strong one. The studies show no such difference, although their learners range from those that imitate a few demonstrations, such as ACT and Diffusion Policy~\cite{aloha,diffusion-policy}, to controllers that practise in simulation, such as BeyondMimic and SONIC~\cite{beyondmimic,sonic}. Of the 21 that gave one correction to several learners or robots, 19 found that it helped every one of them. In the 11 that report the success of several learners, the most tolerant of the error gained about as much as the least tolerant (Fig.~\ref{fig:effect}a and Table~\ref{tab:comparisons}). On a real robot, for example, the success of Diffusion Policy rose from 46 to 57 per cent and that of the large pretrained model $\pi_{0.5}$~\cite{pi05} from 66 to 80, after the mapping from the person's glove to the robot hand had been calibrated under contact~\cite{rid996}. In nine of the 11, the learner that had coped better with the error was also still ahead after the correction. A better learner and a better translation thus add to each other, and neither replaces the other. The third expectation fails as well, and for a simple reason. A learner trained only to reproduce its target cannot tell whether that target is right or wrong.

\begin{table*}
\tablelayout
\setlength{\tablecontentwidth}{\dimexpr\textwidth-18\tabcolsep\relax}
\caption{The studies behind the counts and medians of Section~\ref{sec:consumers}. In each of them a policy was learned, and either the translation or the use of force was changed while the rest was kept the same. Success is the median without and with the change, in per cent, and the gain is the median of the gains within the studies, in points, with the range in brackets. Fig.~\ref{fig:effect} shows the medians for real robots of levels 1 to 4 together, of images and labels and of force or touch, as well as those of the last row.}
\label{tab:comparisons}
\centering
\begin{tabular}{@{}P{0.102\tablecontentwidth}P{0.153\tablecontentwidth}C{0.025\tablecontentwidth}P{0.062\tablecontentwidth}P{0.10\tablecontentwidth}P{0.20\tablecontentwidth}C{0.025\tablecontentwidth}P{0.062\tablecontentwidth}P{0.10\tablecontentwidth}P{0.171\tablecontentwidth}@{}}
\toprule
& & \multicolumn{4}{c}{Real robots} & \multicolumn{4}{c}{Simulation} \\
\cmidrule(lr){3-6}\cmidrule(l){7-10}
What was changed & For example & $n$ & Success & Gain & Studies & $n$ & Success & Gain & Studies \\
\midrule
1 Motion & motion of the camera removed, swapped legs put back & 8 & 36~$\to$~76 & 29 (7 to 71) & \leavevmode\kern-0.25em\cite{egohumanoid-v2,egozero,rid1069,rid4363,rid4458,rid540,rid893,videodex} & 4 & 47~$\to$~72 & 27 (23 to 54) & \leavevmode\kern-0.25em\cite{dexmv,rid1161,rid2574,rid864} \\ \addlinespace[2pt]
2 Kinematics & recording kept within the reach of the robot & 2 & 28~$\to$~68 & 39 (38 to 40) & \leavevmode\kern-0.25em\cite{rid4100,vista-umi} & 2 & 82~$\to$~88 & 6 & \leavevmode\kern-0.25em\cite{rid1006,rid394} \\ \addlinespace[2pt]
3 Contact & contact kept in the mapping or repaired in simulation & 3 & 17~$\to$~83 & 67 (64 to 70) & \leavevmode\kern-0.25em\cite{rid1068,rid19,rid862} & 17 & 47~$\to$~75 & 19 (0 to 71) & \leavevmode\kern-0.25em\cite{beyondcontact,c2dex,genhoi,grail,intermimic,omniretarget,pro-hoi,rgb-human-dex,rid1067,rid120,rid1597,rid231,rid475,rid564,rid705,rid842,rid858} \\ \addlinespace[2pt]
4 Dynamics & references carried out in simulation first & 3 & 5~$\to$~61 & 46 (17 to 90) & \leavevmode\kern-0.25em\cite{egoalign,egoengine,rid2204} & 18 & 51~$\to$~83 & 21 (1 to 92) & \leavevmode\kern-0.25em\cite{dynaretarget,h2o,humanoid-dart,omnitrack,phyres,rid1434,rid1448,rid178,rid290,rid302,rid320,rid362,rid364,rid3938,rid782,rid848,rid949,spider} \\ \addlinespace[2pt]
Levels 1 to 4 & the four rows above taken together & 16 & 23~$\to$~76 & 43 (7 to 90) & as above & 41 & 53~$\to$~78 & 22 (0 to 92) & as above \\ \addlinespace[2pt]
Images and labels & person's arm painted out, actions slowed to the robot's pace & 22 & 35~$\to$~70 & 31 (4 to 82) & \leavevmode\kern-0.25em\cite{airexo-2,dexcap,dexumi,halomi,hudor,human-policy,phantom,rid1076,rid1211,rid1237,rid1522,rid1604,rid1821,rid2321,rid348,rid4022,rid567,rid586,rid686,rid996,umi,whirl} & 1 & 44~$\to$~52 & 8 & \leavevmode\kern-0.25em\cite{rid3824} \\ \addlinespace[2pt]
Force or touch & force or touch sensed, commanded or used in the training & 41 & 40~$\to$~76 & 31 (0 to 83) & \leavevmode\kern-0.25em\cite{act-torque-proxy,chip-adaptive-compliance,ego2contact,fact-egoforce,feel-the-force,flore,forcemimic,glove-force-transfer,lingbot-touch,n0-foundation,neuralactuator,reforce,rid1075,rid1081,rid1082,rid1676,rid1800,rid1801,rid1824,rid1854,rid2418,rid291,rid3107,rid361,rid3712,rid3801,rid3835,rid3868,rid3896,rid3899,rid4006,rid4336,rid4515,rid483,rid806,spark-0,tacclaw,thor2,touchhub,ume-exoskeleton,umi-ft} & 4 & 54~$\to$~82 & 14 (9 to 56) & \leavevmode\kern-0.25em\cite{rid1083,rid305,rid317,touchtwin} \\ \addlinespace[2pt]
Method & one method exchanged for another that keeps the same levels & 27 & 40~$\to$~73 & 28 ($-$28 to 90) & \leavevmode\kern-0.25em\cite{humanego,openhlm,rid1058,rid1163,rid1224,rid1225,rid1425,rid1435,rid1642,rid1791,rid1839,rid2017,rid225,rid360,rid372,rid376,rid4255,rid4411,rid4430,rid660,rid689,rid758,rid914,rid955,rid997,sonic,yoto} & 47 & 70~$\to$~86 & 7 ($-$4 to 77) & \leavevmode\kern-0.25em\cite{beyondretarget,gmr,humanoidmimicgen,humanx,morphometric-imitation,nmr,obj-dex,omnih2o,otretarget,phc,phuma,reactor,rhythm,rid1009,rid1254,rid1357,rid1393,rid1657,rid186,rid1962,rid2014,rid206,rid304,rid342,rid374,rid3930,rid4014,rid4265,rid435,rid496,rid498,rid756,rid757,rid769,rid777,rid819,rid832,rid876,rid901,rid947,rid984,rid999,roboghost,social-humanoid,toporetarget,umr,xretarget} \\
\midrule
Several learners & one correction given to several learners or robots & \multicolumn{8}{P{\dimexpr0.745\tablecontentwidth+14\tabcolsep\relax}@{}}{21 studies, in 19 of which it helped every learner or robot~\cite{airexo-2,dexcap,phyres,rid1006,rid1076,rid1434,rid1448,rid1522,rid178,rid19,rid290,rid394,rid4022,rid567,rid586,rid864,rid949,rid996,spider}, but not in two~\cite{rid1161,vista-umi}. In the 11 that report the success of several learners~\cite{airexo-2,phyres,rid1006,rid1161,rid1522,rid178,rid290,rid4022,rid864,rid949,rid996}, the median is 30~$\to$~58 for the one that coped worst with the error and 53~$\to$~80 for the one that coped best.} \\
\bottomrule
\end{tabular}
\end{table*}

How much a learner gains depends on what is changed in its target, and not every change helps as much as the removal of an error. Merely exchanging one method for another that keeps the same levels brought a smaller gain, on real robots and in simulation alike, and occasionally the new version did worse (Table~\ref{tab:comparisons}). The gain also depends on the motion. In the study with the two-minute dance, which tested other motions as well, two motions in three could be learned in simulation from any of four translations, whereas on the difficult remainder the translation decided between failure and success~\cite{gmr}. An average over many easy motions hides this.

\subsection{Why the Missing Force Goes Unnoticed}\label{sec:success-blind}

Leaving out the force is costly too, but the cost is not always seen. In the typical study on a real robot, a learner succeeded in two trials out of five without force or touch, and in three out of four with it (Fig.~\ref{fig:effect}b). A gripper that had learned from a tactile glove how hard to hold such things as bread, an egg or a bag of crisps succeeded in three trials out of four, whereas one that could only open and close failed every time~\cite{feel-the-force}. In such tasks the missing force is plain to see. Where a task is more forgiving, however, a wrong force easily goes unnoticed, because robots are judged by whether they succeed.

In one study a robot hand was taught to hold a plastic cup with and without the forces of human fingertips. With the human forces, a light grip was enough to hold the cup in all 25 trials. Without them the hand held it just as reliably, but squeezed twice as hard~\cite{glove-force-transfer}. The same applies to the feet. In simulation, two controllers of different origin took a humanoid up onto a platform in practically every trial, but on the real robot the one whose training had ignored the force of landing came down about twice as hard as the one trained to land softly~\cite{tactilestep}.

Neither difference is apparent from the rate of success, which reveals a wrong force only when the task leaves little room for it. One robot opened a drawer about equally well with no commanded force, with a constant force and with a profile estimated from a video of a person. An oven door, however, opened only with the profile or with a pull that reached the robot's safety limit~\cite{rid4302}. As long as robots are tried on tasks as forgiving as the drawer and judged by success alone, the field will underestimate the role of force.

\subsection{When the Person's Force Is Needed}\label{sec:criterion}

That force matters does not mean that it always has to be the person's own. Two kinds of task can do without it. In the first, the movement itself fixes the force, as when a tray rests on one open hand or the whole weight comes down on one foot. The force can then be computed, although a robot will keep to it only if its training asks for it. In the second, almost any force will do, as when a steel mug is moved from one shelf to another, and a policy can find one by trial and error.

In two other kinds neither the movement nor chance will supply the force. In one, exerting a force is the task itself, and whoever wipes a board, pulls a loaded cart or unscrews a jar needs a force that the movement alone does not reveal. The other leaves little room for error. A paper cup, an egg or the arm of a frail patient slips from a weak grip and is harmed by a strong one, and a loose board gives way when too much of the weight is shifted onto it. In tasks of both kinds, the force has to be handed to the robot.

Even a robot that searched for the right grip itself would have to be told how much reserve to keep between slipping and breaking, and this is what the margin of a person expresses. It rests on what people know of the world. They hold a paper cup more gently than a mug, test a loose step before they trust it with their weight, and support a patient in the way that the patient prefers. The first experiments in which a robot was given the person's force bear this out. A robot hand whose grip had been worked out from the forces at a person's fingertips poured from paper cups in 58 of 60 trials, against 48 when it copied the movement alone and squeezed with a force fixed in advance~\cite{kt-wrench-retarget}. A humanoid pulled a loaded cart more reliably after practising half of the time with the hand forces recorded from people than after practising with random forces alone~\cite{thor2}. The fifth level exists for tasks of these two kinds, which include those that bring robots closest to people.

\section{The Road Ahead}\label{sec:road}

\begin{figure*}
\centering
\includegraphics[width=\textwidth]{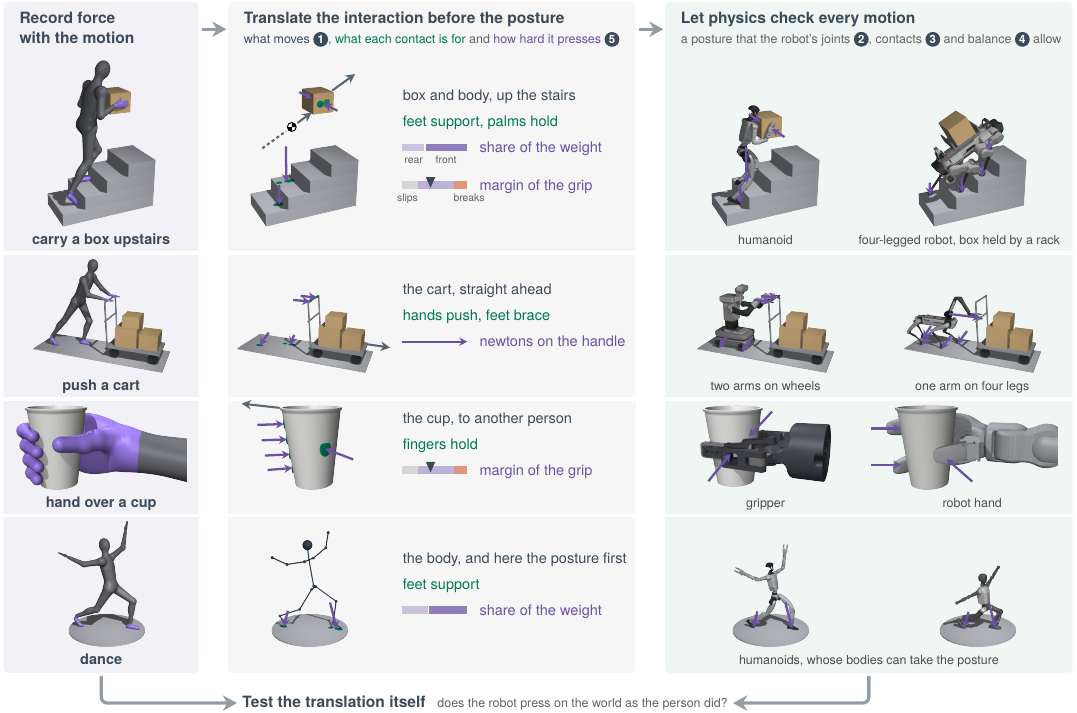}
\caption{The road ahead. Sensors at every contact record what a person does to the world, and each robot then finds a posture of its own. Purple stands for force, green for contact, grey for movement and the numbers for levels.}
\label{fig:road}
\end{figure*}

With none of the three expectations fulfilled, the translation itself has to improve. The preceding sections suggest where to begin, as a skill has turned out to consist of two parts. What happens between the person and the world, such as where the body and the box go, which step carries the weight and how firmly the box is held, belongs to the task and could be recorded once. How a particular body brings this about has to be solved anew for every robot, with tools that already exist. What is missing is a recording that holds the whole of the first part, with the force at every contact, and methods that start from it, check their results and measure how much of the skill was kept. Four recommendations follow, in the order in which a skill passes from person to robot (Fig.~\ref{fig:road}).

\subsection{Record Force with the Motion}\label{sec:rec-force}

The fifth level begins with a force that has to be measured while a person performs the skill. The cheapest place to start is teleoperation, where a person decides how hard the robot presses and the torques of the robot's motors already contain this information. They only have to be stored, and with them the arm of Section~\ref{sec:sources} wiped its board in almost every trial~\cite{act-torque-proxy}. What teleoperation cannot show is how people press when they feel the world with their own body. The next step is therefore to let them wear sensors wherever they press, in gloves and soles first. Grippers with such sensors built in, held or steered by people, have already recorded tens of thousands of hours of touch~\cite{n0-foundation,tacclaw} and show that contact can be recorded on a large scale. Recording the force alone is not enough, however. The newtons under a foot or in a grip cannot simply be handed to another body. The person and the object should therefore be weighed at the same time, and the friction and the breaking load noted, so that the force under a foot becomes a share of the weight and the force in a hand a margin.

Such recordings need not reach the scale of video. The recorded hand forces that helped the humanoid with its cart filled only some twenty hours~\cite{thor2}, and we expect a few hundred hours of people at work, with the force at every contact, to do more than the next million hours without it. Such hours would also make video more useful, as the models that read force or contact from images learn from measurements~\cite{rid4302,rid4336}.

\subsection{Translate the Interaction Before the Posture}\label{sec:rec-interaction}

Even a complete recording has to be translated, and the order in which this is done should change. When a robot is replaced today, its library of motions has to be translated again, starting from the posture of a person whom the new robot may not resemble at all. We recommend that the posture come last. What moves, be it a box, a tool or, when a person walks or climbs, the body itself, comes first, together with its path. Next come the places that are touched and the purpose of each contact, which may be to support, to hold or to push. The force comes third, in the form that suits the purpose, as a share of the weight under a foot, as a margin in a grip, or in newtons where something is pushed. All of this can be written down without mentioning a robot, and only then does each robot solve for its own posture, within the limits of its body and its balance. The finished reference still has to meet all five levels, and what changes is the motion term~\eqref{eq:motion}, which now puts its weights on what the person moved instead of on the person's limbs. The posture of the person enters as a preference where it helps, for instance to keep a humanoid steady or to make its movements easy to read for the people beside it. The one exception is a dance or a gesture, where the posture is itself the message and has to come first. Even then the forces count, for a dancer shifts the weight from foot to foot and lands softly or hard.

The pieces for a translation that starts from the interaction already exist. Given the sequence of the contacts and a simple goal for each, but no recording of a person, a humanoid has learned to jump from stone to stone and to carry a box~\cite{wococo}. A contact can also be moved as long as it still serves its purpose~\cite{beyondcontact}, and the contacts of five fingers can be fitted to a hand with fewer~\cite{rid770}. To bring these methods together, the field needs a common format for interactions more than it needs another solver. A single recording of a person who carries a box up the stairs could then teach a humanoid and a four-legged robot to do the same, each in its own way. The humanoid would hold the box between its palms with the person's margin, while the other would carry it in a rack, where the weight of the box settles the force, and spread its load over four feet instead of two.

\subsection{Let Physics Check Every Motion}\label{sec:rec-physics}

If every robot is to find its own posture, a simulation has to show that the robot can carry out the result. The fourth level should therefore become the default, which is possible today wherever the scene is known or can be rebuilt. A simulator is part of almost every learning pipeline, and even to correct a motion in it takes only between a few seconds and two minutes of computing for each second of motion. Before a collection of robot motion is released, the robot should attempt every motion in simulation, with the contacts of the person in place. A motion that fails should be corrected rather than dropped, and the collection should say how much was changed on the way.

\subsection{Test the Translation Itself}\label{sec:rec-test}

Physics can confirm that a motion is possible, but not that it has kept the skill, and so the translation itself has to be tested. Papers seldom do this and report instead how often the robot succeeded. Only a separate experiment can tell whether a high rate of success is due to the translation, to the learner or to a forgiving task. Three changes of practice would help. Authors can state the RRL of their references and support it with measures that need no policy, such as how far the feet slide or how deep a hand sinks into the object. They can change the translation while the learner stays the same, and train more than once, so that chance is not mistaken for an effect. Finally, they can report more than success, setting the force at each contact beside the person's and including a task that does not forgive a wrong one.

Two experiments are especially worth doing, each on a question that is still open. The first question is whether the interaction transfers more widely than the posture when the whole body is at work, as it does for the hands (Section~\ref{sec:travel}). To answer it, a person carries a box up the stairs while the movement and the force at every contact are recorded. The recording is then passed on twice, once as a posture and once as a path with its contacts and forces, to a humanoid and to a four-legged robot, each with its existing controller. If the posture serves the four-legged robot just as well, the order in which a skill is translated matters little. If the interaction brings the box to the top on both robots, and the posture does so on the humanoid alone, then what has been shown for the hands holds for the whole body.

The second question is whether the force has to be the person's, or whether a robot can find one that is just as good. Here a gripper and a robot hand pass a thin plastic cup of water to a person, once with the margin of the person who showed them how, and once with a margin that was tuned on the robot. If the person's grip does better, human force belongs in every collection that is to teach robots such tasks. If it does not, a margin tuned on the robot will do for tasks of this kind. The answer would take a few thousand trials, which is little beside what the field is about to invest in recording people. The recording cannot wait for the answer, however, because a force that was not measured at the time cannot be measured afterwards.

\section{Conclusion}\label{sec:conclusion}

This Review has asked how much of a person's skill survives the passage into a robot. The posture is the easiest part to keep, but it is also the part that a robot of another kind can use least. The contacts, which some of the earliest systems had kept, were left to the learner by most of those that followed and are now being recovered together with balance. The force with which people stand, push and hold, and without which they could not move at all, is still lost almost everywhere, and no system has yet joined all of it to the balance of a whole body.

None of the three developments expected to replace retargeting makes up for what is lost on the way. More recordings of movement will still lack the force, and a human-like body eases the passage of the posture only between bodies of the same kind. An error in the target, finally, costs a strong learner about as much as a weak one. Retargeting will therefore remain, and it will decide what a robot inherits from us. The more is recorded, the more this matters, as whatever the translation leaves out is missing from every hour. The way forward is to record force with the motion, to translate what a person does to the world before the posture, to let physics check every motion, and to test the translation as carefully as the robot.

Force was not always lost. In 1949 a cable carried the squeeze of an operator's hand to a pair of tongs, but robots that learn from recordings have had no such cable. If they are to carry a box up our stairs, hand us a cup or help us out of bed, the recording has to transmit the force as the cable once did.

\appendix[How the Systems Were Chosen and Graded]\label{app:data}

The literature was gathered by keyword search in arXiv and OpenAlex, with terms for motion retargeting, the transfer from people to robots and between robots, whole-body imitation, teleoperation, hands, force and touch, animals and object-centred translation, and by following citations in both directions, up to December 2026. The 152 systems of Table~\ref{tab:systems} were chosen from it family by family. Starting from the landmark papers of each family of Table~\ref{tab:explicit}, we followed citations and comparisons to the methods that later work builds on or measures itself against, and added the most recent ones. A system had to hand on a translated motion, a contact or a force that can be examined apart from the policy. Methods that translate only inside a policy are the subject of Section~\ref{sec:implicit}, and those that hand over a single static grasp are left out, as it contains no movement. Four pairs of closely related papers count as one system each, dated by the later paper.

Systems are graded on the references that they hand on, so that a method which leaves the contacts to its learner stands below the level at which the learner finally performs. At the fifth level, touch that only locates the contacts or informs the policy does not count as a force that is passed on, although Table~\ref{tab:force} lists it. The levels are cumulative, and a method that obeys the physics but does not keep the contacts, such as OmniTrack~\cite{omnitrack}, therefore stays below the third. At the second, a motion that a model of the robot has carried out in a simulator counts as keeping to the joint limits. Three systems stand below the first level, because their papers do not show that the recorded movement was kept, as when ForceTwin~\cite{forcetwin} hands over the resistance of a door instead.

Three of the authors independently reviewed the papers and the grade of every system. Their judgements agreed almost throughout, and the few cases in doubt were settled by discussion.

The comparisons of Section~\ref{sec:consumers} are those reported in the papers themselves. A study counts as a correction only if the version without the change contained an error. Studies that merely gave the learner more information, other than force or touch, are left out, as they measure an addition and not a correction, and so are those in which the paper leaves open which of the two it was. Force or touch counts as used when the policy senses or commands it, and also when it enters the translation or the training, for example as a reward, a load or a label. Table~\ref{tab:comparisons} cites every study that enters the counts and medians, sorted by what was changed, and one that changed several levels together stands in the row of the one that its authors name first. Each study enters with the mean over all tasks and robots for which it reports success without and with the change. Where a study compares the change with several methods, the strongest of these gives the value without the change. Success is what the study itself defines, which for the motion of a whole body usually means that it was followed to its end, and a few studies report progress or a graded score instead.

\bibliographystyle{IEEEtran}
\bibliography{ref_v9.2}
\end{document}

%% file: fig3.tex
{\figurestyle
\begin{tikzpicture}[x=1mm,y=1mm]
\fill[ink!7, rounded corners=1.2pt] (0.00,-55.50) rectangle (88.00,0.00);
\node[font=\fhead, text=ink, anchor=base west, inner sep=0pt] at (1.60,-3.50) {Movement only};
\node[font=\fnote, text=black!62, anchor=base east, inner sep=0pt] at (86.40,-3.50) {as recorded, enough for levels 1 and 2};
\draw[ink!45, line width=0.5pt] (41.80,-7.05) -- (81.22,-7.05);
\node[font=\fbody, text=ink, anchor=base east, inner sep=0pt] at (40.00,-7.85) {Liber-0~\cite{liber-0}\enspace{\fnote\color{black!55}video, motion gloves}};
\filldraw[fill=ink, draw=white, line width=0.35pt] (81.22,-7.05) circle (1.0);
\node[font=\fnote, text=black!75, anchor=base east, inner sep=0pt, fill=ink!7, inner xsep=0.8pt] at (79.32,-7.85) {over 2{,}200{,}000};
\draw[ink!45, line width=0.5pt] (41.80,-10.35) -- (79.00,-10.35);
\node[font=\fbody, text=ink, anchor=base east, inner sep=0pt] at (40.00,-11.15) {HumanNet~\cite{humannet}\enspace{\fnote\color{black!55}video}};
\filldraw[fill=ink, draw=white, line width=0.35pt] (79.00,-10.35) circle (1.0);
\node[font=\fnote, text=black!75, anchor=base east, inner sep=0pt, fill=ink!7, inner xsep=0.8pt] at (77.10,-11.15) {967{,}000};
\draw[ink!45, line width=0.5pt] (41.80,-13.65) -- (77.22,-13.65);
\node[font=\fbody, text=ink, anchor=base east, inner sep=0pt] at (40.00,-14.45) {GEN-1~\cite{gen-1}\enspace{\fnote\color{black!55}wearable devices}};
\filldraw[fill=ink, draw=white, line width=0.35pt] (77.22,-13.65) circle (1.0);
\node[font=\fnote, text=black!75, anchor=base east, inner sep=0pt, fill=ink!7, inner xsep=0.8pt] at (75.32,-14.45) {over 500{,}000};
\draw[ink!45, line width=0.5pt] (41.80,-16.95) -- (76.62,-16.95);
\node[font=\fbody, text=ink, anchor=base east, inner sep=0pt] at (40.00,-17.75) {GR00T~2~\cite{groot-2}\enspace{\fnote\color{black!55}first-person video}};
\filldraw[fill=ink, draw=white, line width=0.35pt] (76.62,-16.95) circle (1.0);
\node[font=\fnote, text=black!75, anchor=base east, inner sep=0pt, fill=ink!7, inner xsep=0.8pt] at (74.72,-17.75) {400{,}000};
\draw[ink!45, line width=0.5pt] (41.80,-20.25) -- (72.88,-20.25);
\node[font=\fbody, text=ink, anchor=base east, inner sep=0pt] at (40.00,-21.05) {Xiaomi~\cite{xiaomi-robotics-1}\enspace{\fnote\color{black!55}hand-held gripper}};
\filldraw[fill=ink, draw=white, line width=0.35pt] (72.88,-20.25) circle (1.0);
\node[font=\fnote, text=black!75, anchor=base east, inner sep=0pt, fill=ink!7, inner xsep=0.8pt] at (70.98,-21.05) {over 100{,}000};
\draw[ink!45, line width=0.5pt] (41.80,-23.55) -- (68.65,-23.55);
\node[font=\fbody, text=ink, anchor=base east, inner sep=0pt] at (40.00,-24.35) {EgoScale~\cite{egoscale}\enspace{\fnote\color{black!55}first-person video}};
\filldraw[fill=ink, draw=white, line width=0.35pt] (68.65,-23.55) circle (1.0);
\node[font=\fnote, text=black!75, anchor=base east, inner sep=0pt, fill=ink!7, inner xsep=0.8pt] at (66.75,-24.35) {20{,}854};
\draw[ink!45, line width=0.5pt] (41.80,-26.85) -- (67.96,-26.85);
\node[font=\fbody, text=ink, anchor=base east, inner sep=0pt] at (40.00,-27.65) {AIRoA-0~\cite{airoa-0}\enspace{\fnote\color{black!55}hand-held gripper}};
\filldraw[fill=ink, draw=white, line width=0.35pt] (67.96,-26.85) circle (1.0);
\node[font=\fnote, text=black!75, anchor=base west, inner sep=0pt] at (69.86,-27.65) {16{,}151};
\draw[ink!45, line width=0.5pt] (41.80,-30.15) -- (63.96,-30.15);
\node[font=\fbody, text=ink, anchor=base east, inner sep=0pt] at (40.00,-30.95) {Ego4D~\cite{ego4d}\enspace{\fnote\color{black!55}first-person video}};
\filldraw[fill=ink, draw=white, line width=0.35pt] (63.96,-30.15) circle (1.0);
\node[font=\fnote, text=black!75, anchor=base west, inner sep=0pt] at (65.86,-30.95) {3{,}670};
\draw[ink!45, line width=0.5pt] (41.80,-33.45) -- (61.28,-33.45);
\node[font=\fbody, text=ink, anchor=base east, inner sep=0pt] at (40.00,-34.25) {EgoVerse~\cite{egoverse}\enspace{\fnote\color{black!55}first-person video}};
\filldraw[fill=ink, draw=white, line width=0.35pt] (61.28,-33.45) circle (1.0);
\node[font=\fnote, text=black!75, anchor=base west, inner sep=0pt] at (63.18,-34.25) {1{,}362};
\draw[ink!45, line width=0.5pt] (41.80,-36.75) -- (61.13,-36.75);
\node[font=\fbody, text=ink, anchor=base east, inner sep=0pt] at (40.00,-37.55) {Ego-Exo4D~\cite{ego-exo4d}\enspace{\fnote\color{black!55}several cameras}};
\filldraw[fill=ink, draw=white, line width=0.35pt] (61.13,-36.75) circle (1.0);
\node[font=\fnote, text=black!75, anchor=base west, inner sep=0pt] at (63.03,-37.55) {1{,}286{,} all views};
\draw[ink!45, line width=0.5pt] (41.80,-40.05) -- (59.94,-40.05);
\node[font=\fbody, text=ink, anchor=base east, inner sep=0pt] at (40.00,-40.85) {EgoDex~\cite{egodex}\enspace{\fnote\color{black!55}first-person video}};
\filldraw[fill=ink, draw=white, line width=0.35pt] (59.94,-40.05) circle (1.0);
\node[font=\fnote, text=black!75, anchor=base west, inner sep=0pt] at (61.84,-40.85) {829};
\draw[ink!45, line width=0.5pt] (41.80,-43.35) -- (59.48,-43.35);
\node[font=\fbody, text=ink, anchor=base east, inner sep=0pt] at (40.00,-44.15) {SONIC~\cite{sonic}\enspace{\fnote\color{black!55}motion capture}};
\filldraw[fill=ink, draw=white, line width=0.35pt] (59.48,-43.35) circle (1.0);
\node[font=\fnote, text=black!75, anchor=base west, inner sep=0pt] at (61.38,-44.15) {700};
\draw[ink!45, line width=0.5pt] (41.80,-46.65) -- (56.59,-46.65);
\node[font=\fbody, text=ink, anchor=base east, inner sep=0pt] at (40.00,-47.45) {Humanoid-X~\cite{uh1-humanoid-x}\enspace{\fnote\color{black!55}video}};
\filldraw[fill=ink, draw=white, line width=0.35pt] (56.59,-46.65) circle (1.0);
\node[font=\fnote, text=black!75, anchor=base west, inner sep=0pt] at (58.49,-47.45) {240};
\draw[ink!45, line width=0.5pt] (41.80,-49.95) -- (51.76,-49.95);
\node[font=\fbody, text=ink, anchor=base east, inner sep=0pt] at (40.00,-50.75) {AMASS~\cite{amass}\enspace{\fnote\color{black!55}motion capture}};
\filldraw[fill=ink, draw=white, line width=0.35pt] (51.76,-49.95) circle (1.0);
\node[font=\fnote, text=black!75, anchor=base west, inner sep=0pt] at (53.66,-50.75) {over 40};
\draw[ink!45, line width=0.5pt] (41.80,-53.25) -- (45.92,-53.25);
\node[font=\fbody, text=ink, anchor=base east, inner sep=0pt] at (40.00,-54.05) {LAFAN1~\cite{lafan1}\enspace{\fnote\color{black!55}motion capture}};
\filldraw[fill=ink, draw=white, line width=0.35pt] (45.92,-53.25) circle (1.0);
\node[font=\fnote, text=black!75, anchor=base west, inner sep=0pt] at (47.82,-54.05) {4.6};
\fill[bgrobot, rounded corners=1.2pt] (0.00,-88.90) rectangle (88.00,-56.50);
\node[font=\fhead, text=grnd!80!black, anchor=base west, inner sep=0pt] at (1.60,-60.00) {Movement with objects};
\node[font=\fnote, text=black!62, anchor=base east, inner sep=0pt] at (86.40,-60.00) {needed for levels 3 and 4};
\draw[grnd!80!black!45, line width=0.5pt] (41.80,-63.55) -- (54.79,-63.55);
\node[font=\fbody, text=ink, anchor=base east, inner sep=0pt] at (40.00,-64.35) {HiPHI~\cite{hiphi}\enspace{\fnote\color{black!55}motion capture}};
\filldraw[fill=grnd!80!black, draw=white, line width=0.35pt] (54.79,-63.55) circle (1.0);
\node[font=\fnote, text=black!75, anchor=base west, inner sep=0pt] at (56.69,-64.35) {123};
\draw[grnd!80!black!45, line width=0.5pt] (41.80,-66.85) -- (53.27,-66.85);
\node[font=\fbody, text=ink, anchor=base east, inner sep=0pt] at (40.00,-67.65) {DexCanvas~\cite{dexcanvas}\enspace{\fnote\color{black!55}motion capture, hand}};
\filldraw[fill=grnd!80!black, draw=white, line width=0.35pt] (53.27,-66.85) circle (1.0);
\node[font=\fnote, text=black!75, anchor=base west, inner sep=0pt] at (55.17,-67.65) {70};
\draw[grnd!80!black!45, line width=0.5pt] (41.80,-70.15) -- (51.99,-70.15);
\node[font=\fbody, text=ink, anchor=base east, inner sep=0pt] at (40.00,-70.95) {FORM-HOI~\cite{form-hoi}\enspace{\fnote\color{black!55}cameras, body}};
\filldraw[fill=grnd!80!black, draw=white, line width=0.35pt] (51.99,-70.15) circle (1.0);
\node[font=\fnote, text=black!75, anchor=base west, inner sep=0pt] at (53.89,-70.95) {44};
\draw[grnd!80!black!45, line width=0.5pt] (41.80,-73.45) -- (51.32,-73.45);
\node[font=\fbody, text=ink, anchor=base east, inner sep=0pt] at (40.00,-74.25) {GigaHands~\cite{gigahands}\enspace{\fnote\color{black!55}cameras, hands}};
\filldraw[fill=grnd!80!black, draw=white, line width=0.35pt] (51.32,-73.45) circle (1.0);
\node[font=\fnote, text=black!75, anchor=base west, inner sep=0pt] at (53.22,-74.25) {34};
\draw[grnd!80!black!45, line width=0.5pt] (41.80,-76.75) -- (50.14,-76.75);
\node[font=\fbody, text=ink, anchor=base east, inner sep=0pt] at (40.00,-77.55) {HOI4D~\cite{hoi4d}\enspace{\fnote\color{black!55}cameras, hands}};
\filldraw[fill=grnd!80!black, draw=white, line width=0.35pt] (50.14,-76.75) circle (1.0);
\node[font=\fnote, text=black!75, anchor=base west, inner sep=0pt] at (52.04,-77.55) {22};
\draw[grnd!80!black!45, line width=0.5pt] (41.80,-80.05) -- (50.12,-80.05);
\node[font=\fbody, text=ink, anchor=base east, inner sep=0pt] at (40.00,-80.85) {InterAct~\cite{interact-hoi}\enspace{\fnote\color{black!55}motion capture}};
\filldraw[fill=grnd!80!black, draw=white, line width=0.35pt] (50.12,-80.05) circle (1.0);
\node[font=\fnote, text=black!75, anchor=base west, inner sep=0pt] at (52.02,-80.85) {22};
\draw[grnd!80!black!45, line width=0.5pt] (41.80,-83.35) -- (48.90,-83.35);
\node[font=\fbody, text=ink, anchor=base east, inner sep=0pt] at (40.00,-84.15) {HOT3D~\cite{hot3d}\enspace{\fnote\color{black!55}headsets, hands}};
\filldraw[fill=grnd!80!black, draw=white, line width=0.35pt] (48.90,-83.35) circle (1.0);
\node[font=\fnote, text=black!75, anchor=base west, inner sep=0pt] at (50.80,-84.15) {14};
\draw[grnd!80!black!45, line width=0.5pt] (41.80,-86.65) -- (48.02,-86.65);
\node[font=\fbody, text=ink, anchor=base east, inner sep=0pt] at (40.00,-87.45) {OMOMO~\cite{omomo}\enspace{\fnote\color{black!55}motion capture}};
\filldraw[fill=grnd!80!black, draw=white, line width=0.35pt] (48.02,-86.65) circle (1.0);
\node[font=\fnote, text=black!75, anchor=base west, inner sep=0pt] at (49.92,-87.45) {10};
\fill[bgforce, rounded corners=1.2pt] (0.00,-132.20) rectangle (88.00,-89.90);
\node[font=\fhead, text=fid, anchor=base west, inner sep=0pt] at (1.60,-93.40) {Movement with touch or force};
\node[font=\fnote, text=black!62, anchor=base east, inner sep=0pt] at (86.40,-93.40) {needed for level 5};
\draw[fid!45, line width=0.5pt] (41.80,-96.95) -- (69.63,-96.95);
\node[font=\fbody, text=ink, anchor=base east, inner sep=0pt] at (40.00,-97.75) {NeoData~\cite{n0-foundation}\enspace{\fnote\color{black!55}force from touch images}};
\filldraw[fill=fid, draw=white, line width=0.35pt] (69.63,-96.95) circle (1.0);
\node[font=\fnote, text=black!75, anchor=base east, inner sep=0pt, fill=bgforce, inner xsep=0.8pt] at (67.73,-97.75) {over 30{,}000};
\draw[fid!45, line width=0.5pt] (41.80,-100.25) -- (66.66,-100.25);
\node[font=\fbody, text=ink, anchor=base east, inner sep=0pt] at (40.00,-101.05) {TacClaw~\cite{tacclaw}\enspace{\fnote\color{black!55}relative touch}};
\filldraw[fill=white, draw=fid, line width=0.7pt] (66.66,-100.25) circle (0.88);
\node[font=\fnote, text=black!75, anchor=base west, inner sep=0pt] at (68.56,-101.05) {over 10{,}000};
\draw[fid!45, line width=0.5pt] (41.80,-103.55) -- (63.70,-103.55);
\node[font=\fbody, text=ink, anchor=base east, inner sep=0pt] at (40.00,-104.35) {LingBot-Touch~\cite{lingbot-touch}\enspace{\fnote\color{black!55}relative touch}};
\filldraw[fill=white, draw=fid, line width=0.7pt] (63.70,-103.55) circle (0.88);
\node[font=\fnote, text=black!75, anchor=base west, inner sep=0pt] at (65.60,-104.35) {3{,}333};
\draw[fid!45, line width=0.5pt] (41.80,-106.85) -- (62.32,-106.85);
\node[font=\fbody, text=ink, anchor=base east, inner sep=0pt] at (40.00,-107.65) {FACT~\cite{fact-egoforce}\enspace{\fnote\color{black!55}pressure, fingertips}};
\filldraw[fill=fid, draw=white, line width=0.35pt] (62.32,-106.85) circle (1.0);
\node[font=\fnote, text=black!75, anchor=base west, inner sep=0pt] at (64.22,-107.65) {2{,}000};
\draw[fid!45, line width=0.5pt] (41.80,-110.15) -- (60.45,-110.15);
\node[font=\fbody, text=ink, anchor=base east, inner sep=0pt] at (40.00,-110.95) {Spark-0~\cite{spark-0}\enspace{\fnote\color{black!55}pressure, hand}};
\filldraw[fill=fid, draw=white, line width=0.35pt] (60.45,-110.15) circle (1.0);
\node[font=\fnote, text=black!75, anchor=base west, inner sep=0pt] at (62.35,-110.95) {1{,}000};
\draw[fid!45, line width=0.5pt] (41.80,-113.45) -- (58.58,-113.45);
\node[font=\fbody, text=ink, anchor=base east, inner sep=0pt] at (40.00,-114.25) {TouchScale~\cite{touchscale}\enspace{\fnote\color{black!55}pressure, hand}};
\filldraw[fill=fid, draw=white, line width=0.35pt] (58.58,-113.45) circle (1.0);
\node[font=\fnote, text=black!75, anchor=base west, inner sep=0pt] at (60.48,-114.25) {500};
\draw[fid!45, line width=0.5pt] (41.80,-116.75) -- (52.74,-116.75);
\node[font=\fbody, text=ink, anchor=base east, inner sep=0pt] at (40.00,-117.55) {AddBiomechanics~\cite{addbiomechanics-data}\enspace{\fnote\color{black!55}full force, feet}};
\filldraw[fill=fid, draw=white, line width=0.35pt] (52.74,-116.75) circle (1.0);
\node[font=\fnote, text=black!75, anchor=base west, inner sep=0pt] at (54.64,-117.55) {58};
\draw[fid!45, line width=0.5pt] (41.80,-120.05) -- (49.90,-120.05);
\node[font=\fbody, text=ink, anchor=base east, inner sep=0pt] at (40.00,-120.85) {DexHLM~\cite{dexhlm}\enspace{\fnote\color{black!55}pressure, both hands}};
\filldraw[fill=fid, draw=white, line width=0.35pt] (49.90,-120.05) circle (1.0);
\node[font=\fnote, text=black!75, anchor=base west, inner sep=0pt] at (51.80,-120.85) {20};
\draw[fid!45, line width=0.5pt] (41.80,-123.35) -- (49.89,-123.35);
\node[font=\fbody, text=ink, anchor=base east, inner sep=0pt] at (40.00,-124.15) {Thor2~\cite{thor2}\enspace{\fnote\color{black!55}force, both hands}};
\filldraw[fill=fid, draw=white, line width=0.35pt] (49.89,-123.35) circle (1.0);
\node[font=\fnote, text=black!75, anchor=base west, inner sep=0pt] at (51.79,-124.15) {over 20};
\draw[fid!45, line width=0.5pt] (41.80,-126.65) -- (46.20,-126.65);
\node[font=\fbody, text=ink, anchor=base east, inner sep=0pt] at (40.00,-127.45) {OpenTouch~\cite{opentouch}\enspace{\fnote\color{black!55}relative touch}};
\filldraw[fill=white, draw=fid, line width=0.7pt] (46.20,-126.65) circle (0.88);
\node[font=\fnote, text=black!75, anchor=base west, inner sep=0pt] at (48.10,-127.45) {5};
\draw[fid!45, line width=0.5pt] (41.80,-129.95) -- (46.14,-129.95);
\node[font=\fbody, text=ink, anchor=base east, inner sep=0pt] at (40.00,-130.75) {EgoPressure~\cite{egopressure}\enspace{\fnote\color{black!55}pressure, table top}};
\filldraw[fill=fid, draw=white, line width=0.35pt] (46.14,-129.95) circle (1.0);
\node[font=\fnote, text=black!75, anchor=base west, inner sep=0pt] at (48.04,-130.75) {5};
\draw[ink!60, line width=0.4pt] (41.80,-132.50) -- (41.80,-133.30);
\node[font=\fnote, text=black!70, anchor=base, inner sep=0pt] at (41.80,-135.70) {1};
\draw[ink!60, line width=0.4pt] (48.02,-132.50) -- (48.02,-133.30);
\draw[ink!60, line width=0.4pt] (54.23,-132.50) -- (54.23,-133.30);
\node[font=\fnote, text=black!70, anchor=base, inner sep=0pt] at (54.23,-135.70) {100};
\draw[ink!60, line width=0.4pt] (60.45,-132.50) -- (60.45,-133.30);
\draw[ink!60, line width=0.4pt] (66.66,-132.50) -- (66.66,-133.30);
\node[font=\fnote, text=black!70, anchor=base, inner sep=0pt] at (66.66,-135.70) {10{,}000};
\draw[ink!60, line width=0.4pt] (72.88,-132.50) -- (72.88,-133.30);
\draw[ink!60, line width=0.4pt] (79.09,-132.50) -- (79.09,-133.30);
\node[font=\fnote, text=black!70, anchor=base, inner sep=0pt] at (79.09,-135.70) {1 million};
\node[font=\fnote, text=black!70, anchor=base east, inner sep=0pt] at (38.60,-135.70) {hours, logarithmic scale};
\end{tikzpicture}}%